\documentclass[11pt,letterpaper]{article}

\usepackage[margin=1in,headheight=15pt,headsep=18pt,footskip=28pt]{geometry}
\usepackage[T1]{fontenc}
\usepackage{lmodern}
\usepackage{amsmath,amssymb,amsthm,booktabs,graphicx,tikz}
\usepackage{microtype}
\usepackage{placeins}
\usepackage[hidelinks,bookmarksdepth=2,bookmarksnumbered=true,pdfdisplaydoctitle=true]{hyperref}
\hypersetup{pdfauthor={Haorui Yu, Boru Deng, Xingyu Liu},
pdftitle={Neighborhood Growth and the Sample Complexity of Differentially
Private Learning},
 pdfsubject={PAC learning, differential privacy and sample expansion}}
\makeatletter
\renewcommand{\@maketitle}{%
  \begin{center}
    {\LARGE\bfseries\@title\par}
    \vspace{1em}
    {\large\begin{tabular}{c}\@author\end{tabular}\par}
  \end{center}}
\makeatother
\newtheorem{theorem}{Theorem}[section]
\newtheorem{lemma}[theorem]{Lemma}
\newtheorem{proposition}[theorem]{Proposition}
\newtheorem{corollary}[theorem]{Corollary}
\theoremstyle{definition}
\newtheorem*{sampledef}{Definition}
\newtheorem{definition}[theorem]{Definition}
\newtheorem*{claim}{Claim}
\newcommand{\cH}{\mathcal H}
\newcommand{\cX}{\mathcal X}
\newcommand{\F}{\mathbb F}
\newcommand{\E}{\mathbb E}
\newcommand{\ind}{\mathbf 1}
\newcommand{\vc}{\operatorname{VC}}
\newcommand{\ld}{\operatorname{Ldim}}
\allowdisplaybreaks[1]
\newcommand{\G}{\mathcal S}
\newcommand{\dd}{\partial}
\newcommand{\MP}{M^{\rm ag}}
\newcommand{\fit}{\mathrm{fit}}
\newcommand{\VP}{\mathsf V}

\newcommand{\arxivref}[1]{\href{https://arxiv.org/abs/#1}{arXiv:#1}}

\title{Neighborhood Growth and the Sample Complexity\\
       of Differentially Private Learning}
\author{Haorui Yu\qquad Boru Deng\qquad Xingyu Liu\\[4pt]
  \normalsize Sichuan University}
\date{}
\begin{document}
\markright{\small\itshape Neighborhood growth and private learning}
\maketitle

\begin{abstract}
We characterize the cost of private learning by counting neighbors
of realizable samples. Let $k_*$ be the supremum of the positive
integers $k$ for which some finite nonempty set $S$ of such samples
(multisets of a common length $m\ge1$)
has the following property. If one predictor makes at most a $1/64$
fraction of errors on the pooled records of $\varnothing\ne A\subseteq S$,
then changing at most $\lfloor m/k\rfloor$ records in members of $A$
reaches at least $k|A|$ members of $S$.

For every nonempty class of total binary concepts on a nonempty domain,
the sample complexity of $(1,n^{-p})$-differentially private PAC learning
is $\Theta_p(k_*\log(1+k_*))$ for fixed $1<p<\infty$. This holds for
both realizable and agnostic learning, with error (respectively, excess
error) and failure probability fixed at $1/10$. We allow arbitrary
predictors, require replacement privacy on all inputs and consider
countably supported populations.

Varying the edit radius and the expansion factor independently gives
a growth curve. Its restriction to a fixed unlabeled sample recovers the
VC bound. The full curve determines the cost of pure privacy and gives
a composition law for products. For thresholds on $N$ points the
approximate privacy bound above is of order $u\log(eu)$, where
$u=1+\log^*N$. A reduction to thresholds yields matching bounds for
every class of VC dimension one.
\end{abstract}

\section{Introduction}\label{s:intro}

Two concept classes of the same VC dimension require comparable
numbers of examples for PAC learning at fixed accuracy and confidence
\cite{behw,han,vc}. For differential privacy \cite{klnrs} the
equivalence with online learnability \cite{ablmm} suggests a role for
the Littlestone dimension \cite{littlestone}. At the parameters we
study, $(1,n^{-p})$ privacy on $n$ examples with fixed $1<p<\infty$,
a total binary class has finite sample complexity exactly when this
dimension is finite (see the argument following Theorem~\ref{t:assemble}).

How much do the two dimensions together tell us? Dharangutte and
Sanyal \cite[Theorem~3]{ds} gave classes with equal dimensions
but different sample costs at the same privacy parameters. At slack $1/(2n^{1.1})$, Stemmer
and Tsfadia \cite[Theorem~1.1]{st} obtained a lower bound of
$\Omega(L\log L)$ even for $\vc\le2$ and $\ld\le L$.

Consider $d$ disjoint copies of $\F_q^2$. In the first class we
mark one point in each of two prescribed disjoint $q$-element sets
on every plane. In the second we mark the graph of an affine function
$x\mapsto ax+b$ on every plane. Two distinct positives on a plane
determine its labeling in either class.

\begin{table}[htbp]
\centering
\small
\renewcommand{\arraystretch}{1.16}
\begin{tabular*}{.98\linewidth}{@{\extracolsep{\fill}}lccccc@{}}
\toprule
Positive set per plane & Class size & VC & Littlestone & $k_*$ & Private
cost $M_p$\\
\midrule
Two points & $q^{2d}$ & $2d$ & $2d$ & $\Theta(d/\log d)$ & $\Theta(d)$\\
An affine line & $q^{2d}$ & $2d$ & $2d$ & $\Theta(d)$ & $\Theta_p(d\log d)$\\
\bottomrule
\end{tabular*}
\caption[Pairs of points and affine lines]{Two classes on $dq^2$ points,
as $d$ grows and $q\ge d$ ranges
over prime powers. The last column uses $(1,n^{-p})$ privacy for
fixed $1<p<\infty$. Proposition~\ref{p:planes} gives the last two
columns.}\label{tab:planes}
\end{table}

On one plane both problems take $O_p(1)$ examples, uniformly in $q$.
Why should repeating the experiment on $d$ planes cost an extra factor
of $\log d$ for lines?

\subsection{Expansion of realizable samples}\label{s:flagship}

For each affine function $f$, form a sample with the graph of $f$ labeled
positive and that of $f+1$ labeled negative. For any fixed predictor,
the fraction of these samples on which its error is at most $1/4$
is bounded by $4/q$ (Section~\ref{s:lines}). In a concatenation of
$d$ such samples we
can switch to \emph{any} line on one plane by replacing just $1/d$ of
the records. The two counts that matter here are how many samples one
predictor can fit and how many more lie within a few edits of them.

Let $\cH$ be a nonempty class of functions from a nonempty set $\cX$ to
$\{0,1\}$. A sample is a multiset of labeled points, realizable if some
$h\in\cH$ agrees with every label. A predictor may be any binary
function on $\cX$.

\begin{sampledef}[Sample expansion]
Let $S$ be a finite nonempty set of distinct realizable samples of a
common length $m\ge1$. Pool the samples in a nonempty $A\subseteq S$,
writing $n_A(x,y)$ for the number of occurrences of $(x,y)$ in the pool.
We define the \emph{conflict} of $A$ by
\[
       c(A)=\frac{1}{m|A|}\sum_{x\in\cX}\min\{n_A(x,0),n_A(x,1)\}.
\]
The neighborhood $A^r$ consists of the samples in $S$ obtainable from
some member of $A$ by at most $\lfloor rm\rfloor$ replacements. Let
$k_*(\cH)$ be the supremum of the integers $k\ge1$ for which there exist
$m$ and $S$ satisfying
\[
  c(A)\le 1/64\quad\Longrightarrow\quad
       |A^{1/k}|\ge k|A| \qquad\text{for every nonempty } A\subseteq S.
\]
\end{sampledef}

Pointwise majority makes exactly $m|A|c(A)$ mistakes on the pool, the
fewest possible. Thus $S$ must expand around every collection that one
predictor fits on average, even if the predictor lies outside $\cH$.
A singleton witnesses $k=1$, and $k_*$ can be infinite.

Write $M_p$ and $\MP_p$ for the least positive sample sizes in the
realizable and agnostic models, respectively, under $(1,n^{-p})$
differential privacy at length $n$. Privacy applies to every pair of
inputs differing by one replacement. For each countably supported
population we require, with probability at least $9/10$, error at most
$1/10$ in the realizable case and excess error at most $1/10$ over the
infimum for $\cH$ in the agnostic case.

\begin{theorem}[Sample complexity from expansion]\label{t:main}
For every such $\cH$ and every fixed $1<p<\infty$, writing
$k_*=k_*(\cH)$, we have
\[
      \MP_p(\cH)\asymp_p M_p(\cH)\asymp_p k_*\log(1+k_*).
\]
The constants depend only on $p$. In particular, the three quantities
are finite or infinite together.
\end{theorem}

Nissim, Stemmer and Tsfadia \cite[Open Question~1]{nst} ask for a
combinatorial measure of the private sample complexity of each class.
Our answer at these parameters is an isoperimetric condition on finite
sets of samples. The class enters only through the samples it realizes.
Unlike shattering, the condition permits the underlying points to
vary from one sample to the next. Checking a proposed witness involves
only counts of records and edits, with no quantification over learners.

For instance, $k_*\ge2$ precisely when two concepts
agree somewhere and disagree elsewhere. Indeed, take one point of each
kind. The two labelings give samples at distance one whose pool has
conflict $1/4$, so only the singletons must expand. Conversely, if every
pair of distinct concepts disagrees everywhere, fix any sample in $S$
and collect all samples realized by the same concept. Their conflict is
zero and leaving the collection requires replacing every record.

For larger $k$ even the length of the samples in a witness is constrained.
Assign independent fair bits to the points occurring in $S$. Since each
sample of length $m$ is fitted exactly with probability at least $2^{-m}$,
some predictor fits a set $A_0$ of at
least $2^{-m}|S|$ samples. Each enlargement $A_{i+1}=A_i^{1/k}$ increases
the error of that predictor by at most $1/k$ along any path, so its error
on every member of $A_i$ is at most $i/k$. Thus expansion applies at each
of the first $j=1+\lfloor k/64\rfloor$ steps, and
\[
      1\ge\frac{|A_j|}{|S|}\ge k^j\,\frac{|A_0|}{|S|}
      \ge k^j 2^{-m}.
\]
It follows that $m\ge(k/64)\log_2 k$. Starting from any one sample gives
$|S|\ge k^{1+\lfloor k/64\rfloor}$. Section~\ref{s:rate} gives a matching
length bound when $k\log(ek)$ is at most a sufficiently small multiple
of $M_2$, and shows why any fixed tolerance in $(0,1/2)$ works in place
of $1/64$, with constants depending on the tolerance.

\subsection{Neighborhood growth and the cost of privacy}\label{s:intro-growth}

The definition ties the expansion factor $k$ to the edit radius $1/k$.
Separating the two makes it possible to ask what happens if, as in the
definition of shattering, we keep the points fixed and vary only their
labels.

For $0<r\le1$ let
\[
 g(r)=\log\sup_{m,S}\min_{\substack{\varnothing\ne A\subseteq S\\
                         c(A)\le1/64}}\frac{|A^r|}{|A|},
\]
where the supremum ranges over $m\ge1$ and finite nonempty sets $S$ of
realizable length-$m$ samples. Write $g_{=}(r)$ for the same quantity
when all samples in $S$ must have the same unlabeled multiset. With
$M_0$ denoting the nonprivate cost and $M_\infty$ the pure privacy cost
at $\varepsilon=1$, our bounds take the form
\begin{equation}\label{e:intro}
\begin{aligned}
 M_0(\cH)&\asymp 1+\vc(\cH)
          \asymp 1+\sup_{0<r\le1} \frac{g_{=}(r)}r,\\[2pt]
 M_2(\cH)&\asymp 1+\sup_{0<r\le1} \frac{\min\{g(r),\log(e/r)\}}r,\\[2pt]
 M_\infty(\cH)&\asymp 1+\sup_{0<r\le1} \frac{g(r)}r .
\end{aligned}
\end{equation}
For a fixed multiset of points we can compare the traces of $\cH$ with
a shattered cube (Section~\ref{s:count}). When the points themselves
may change, the two privacy guarantees differ in how much growth they
detect. At radius $r$, pure privacy counts the entire logarithm of the
expansion factor. With additive error $1/n^2$, an expansion factor of
$e/r$ already contributes as much as an arbitrarily large one.

For example, let $\mathcal T_N$ consist of all initial segments of $[N]$,
including $\varnothing$ and $[N]$. Write $u=1+\log^*N$ for $N\ge2$.
At radius of order $1/j$ the two contributions to growth are the $j$th
iterated binary logarithm of $N$ (stopped at one) and $\log(ej)$.
Writing $F_j$ for their sum, Theorem~\ref{t:ordered} gives
$g(c/j)\lesssim F_j\lesssim g(\min\{1,C/j\})$ for $1\le j\le u$.
By $j=u$ the first term has fallen to one. The second still reaches
the cap in \eqref{e:intro} up to constants, and the bounds at smaller
radii show that we have found the right scale. In particular,
\[
 k_*(\mathcal T_N)\asymp u,\qquad
 M_p(\mathcal T_N)\asymp_p u\log(eu)
                          \qquad(1<p<\infty\text{ fixed}).
\]
In Section~\ref{sec:vcone} we use the same calculation for every class of
VC dimension one.

\subsection{Products and the role of the growth curve}

Return to the lines in Table~\ref{tab:planes}. On one plane
$g(1)\asymp\log q$, of which only one unit counts toward $M_2$ in
\eqref{e:intro}. On $d$ planes the very same change of line can take
place at radius $1/d$. The cap there is $\log(ed)$. Thus a calculation
that discards the excess growth of each factor before taking the
product can lose precisely the logarithm we set out to explain.

For a factor $\cH_i$ with growth $g_i$, keep the height $t$ of the cap
as a parameter and put
\begin{equation}\label{e:V}
       \VP_i(t)=1+\sup_{0<r\le1}\frac{\min\{t,g_i(r)\}}r
            \qquad(1\le t\le\infty).
\end{equation}
We omit the cap at $t=\infty$ and sometimes write $\VP_{\cH}$ to
indicate the class. The following theorem specifies a single height at
which to evaluate all the factors, even when only certain combinations
of them are allowed.

\begin{theorem}[Composition at a common height]\label{t:assemble}
Let $\mathcal I$ be a finite family of finite sets with at least one
nonempty member. For the indices in their union, let $\cH_i$ be
nonsingleton classes on pairwise disjoint domains with
$a_i=k_*(\cH_i)<\infty$. A concept in $\mathcal A$ chooses $I\in\mathcal
I$, labels each block $i\in I$ by an arbitrary member of $\cH_i$ and is
zero on all other blocks. Put
\[
 T=\max_{I\in\mathcal I}\sum_{i\in I}a_i,\qquad H=\log(eT),\qquad
 D=\max_{I\in\mathcal I}\sum_{i\in I}a_i\log(ea_i).
\]
Then
\[
    \frac D H\ \lesssim\ k_*(\mathcal A)
     \ \asymp\ \frac1H\max_{I\in\mathcal I}\sum_{i\in I}\VP_i(H)
     \ \lesssim\ T .
\]
More generally, for any $p_0>1$, uniformly over $p_0\le p\le\infty$,
\begin{equation}\label{e:readout}
    M_p(\mathcal A)\asymp_{p_0}
       \max_{I\in\mathcal I}\sum_{i\in I}\VP_i(t),
       \qquad t=p\log(epT).
\end{equation}
For pure privacy take $t=\infty$.
\end{theorem}

In particular, the set $I$ that determines the height $H$ need not be
the one that determines the cost. The two can even be disjoint
(Section~\ref{s:lines}). Knowledge of the numbers $a_i$ alone gives the
outer bounds, which can differ by an unbounded factor.

For comparison, if $v=\vc(\cH)$ and $L=\ld(\cH)$, then
\[
           \frac{1+v}{\log(e+v)}\lesssim k_*(\cH)\lesssim 1+L.
\]
The VC lower bound and Theorem~\ref{t:main} give the first inequality,
with the left side interpreted as infinity for infinite $v$. For $1\le
L<\infty$, choose the intended length $n=\lceil C L\log(eL)\rceil$
before invoking Moran and Yan \cite[Theorem~1]{my}. At fixed accuracy
and confidence their learner with add/remove parameters $(1/2,1/(3n^2))$
uses at most $C_0L\log(eLn)\le n$ examples for large $C$. We can ignore
any unused examples because the slack was chosen for length $n$.
Implementing a replacement by a deletion and an insertion gives slack
$(1+\sqrt e)/(3n^2)<1/n^2$, so $M_2\le n$ and the upper bound follows
from Theorem~\ref{t:main}. The case $L=0$ is immediate for a singleton.
If $L=\infty$, finite restrictions contain arbitrarily long threshold
classes \cite[Theorem~3]{alm}, so Theorem~\ref{t:ordered} gives $M_2=\infty$.
Theorem~\ref{t:main} transfers this finiteness criterion to every fixed
$1<p<\infty$.

Table~\ref{tab:planes} attains both ends of this range with $v=L=2d$.
Varying the number $b$ of planes on which we use lines, and using points
on the remaining $d-b$ planes, gives $k_*\asymp d/\log d+b$ for $d\ge2$
and $q\ge d$. In this way we obtain all intermediate orders without
changing either dimension or the number of concepts.

\subsection{Proof overview}\label{s:overview}

On a finite domain let $Q_x(h)$ be the probability that a learner
outputs $h$ on input $x$. Under $(1,0)$ privacy we have
$\sum_h\max_{x'}Q_{x'}(h)\le e$ over inputs $x'$ at most one edit
from $x$, since each maximum is at most $eQ_x(h)$. This sum already
measures expansion. For each $h$, enlarging a level set of $Q_x(h)$
by one edit gives the corresponding level set of the neighborhood
maximum.

The maximizing neighbor may depend on $h$. Under approximate privacy
the same argument would charge the additive error once for each
possible output. Instead,
Section~\ref{s:transfer} compares a sample with a neighbor through the
records they share. We bound the total probability lost when the records
to be deleted may be chosen \emph{after} the predictor is known. For
a learner on $s$ examples with slack $s^{-2}$ the resulting estimate is
$g(r)=O(sr)$ up to radii of order $\log(es)/s$. At larger radii the cap
in \eqref{e:intro} suffices.

In the other direction, suppose we can always find a set of small
conflict that expands slowly. We could output its majority predictor
with probability decreasing in the distance to the set. But the set
might miss a particular sample altogether, and taking more sets could
assign too much probability to another sample. Section~\ref{s:spaces}
lets an adversary put weight on any sample. Minimax then supplies a
weighted cover in which the total weight near each sample is controlled
by the weight covering it. The hypothesis of our theorem counts
distinct samples, so we still have to justify this use of arbitrary
weights. Section~\ref{s:ordinary} encodes copies as distinct realizable
samples on the original domain.

Section~\ref{s:products} uses the growth bound at a common height
to allocate records among the factors of a product. For lines and
thresholds we exhibit growth directly by resampling part of a sample
(Sections~\ref{s:lines} and~\ref{s:ordered}). In Section~\ref{sec:vcone}
the order structure needed for the threshold calculation reappears
along chains in a tree.

\subsection{Scope and related work}

Nissim, Stemmer and Tsfadia \cite[footnotes 1, 2 and 4]{nst} do not
prescribe the form of the combinatorial measure in Open Question~1 and
suppress dependence on the learning parameters. They take $\varepsilon$
to be a small constant and $\delta$ much smaller than $1/n$. Our answer
fixes accuracy and confidence and treats $\delta(n)=n^{-p}$ for each
fixed $1<p<\infty$. Section~\ref{s:scope} extends Theorem~\ref{t:main} to
any fixed $\varepsilon>0$ with constants depending also on $\varepsilon$.
Section~\ref{s:open} discusses other schedules and the separate question
about finite classes.

Point functions already illustrate how loose the pure privacy upper
bound $O(\log|\cH|)$ for finite classes \cite{klnrs} can be. Requiring
a point function as output costs logarithmically many examples, whereas
allowing an arbitrary predictor brings the cost down to a constant
\cite{bbkn,bns}. Beimel, Nissim and Stemmer \cite{bns} characterized
the general improper cost
by probabilistic representation dimension, which Feldman and Xiao
\cite{fx} related to one-way communication complexity. Affine lines over
prime fields play a role in their separation. The last line of
\eqref{e:intro} recovers the pure cost from the same neighborhoods that
enter the approximate privacy formula.

For total binary classes, Alon et al.\ \cite{alm} and Bun, Livni and
Moran \cite{blm} established the equivalence of approximate private
learnability and online learnability. Bounds in terms of Littlestone
dimension have since improved from polynomial to nearly linear
\cite{ggkm,lyu,my}. For partial binary classes \cite{ahhm}, Fioravanti et al.\
\cite{fhmst} proved that finite Littlestone dimension remains necessary.
Two constructions show why we assume totality throughout. D'Ambrosio
\cite{damb} gives an explicit countable partial class, and Moran,
Shlimovich and Yan \cite{msy} use cliques in random graphs. In both
cases the Littlestone dimension is one and private learning is impossible.

For thresholds, Bun et al.\ \cite{bnsv} proved an iterated logarithm
lower bound for proper learners. Alon et al.\ \cite[Theorem~1]{alm}
proved $\Omega(\log^* N)$ for improper learners at error and failure
probability $1/16$, $\varepsilon=0.1$ and $\delta=O(1/(n^2\log n))$. At
the same error, confidence and $\varepsilon$, Dharangutte and Sanyal
\cite[Theorem~4 and Corollary~1]{ds} obtain this lower bound for
$\delta\le c/(9n)$ with a universal $c>0$. Every fixed $p>1$ gives
$n^{-p}$ in this range for sufficiently large $n$.

Kaplan et al.\ \cite{klmns} reduced the upper bound to polynomial
dependence on $\log^* N$. At fixed accuracy, confidence and privacy
multiplier, Cohen et al.\ \cite[Theorem~3.9]{clnss} give
$O(u\log^2(u/\delta))$. Choosing $\delta=n^{-p}$ at the intended length
$n=\lceil C_p u\log^2(eu)\rceil$ and ignoring unused records yields
$O_p(u\log^2(eu))$. At our parameters, Theorem~\ref{t:ordered} shows that
exactly one factor of $\log(eu)$ is necessary for fixed $1<p<\infty$. For
VC dimension one, Yan \cite[Theorem~1]{yan} gives an improper upper bound
with a similar squared logarithm and $u=2+\log^*\ld(\cH)$.
Theorem~\ref{t:vcone} gives matching bounds throughout $p\ge p_0>1$.

Our choice of lines in Table~\ref{tab:planes} has two antecedents.
Dharangutte and Sanyal \cite[Theorem~7]{ds} embed independent line
classes in a class of linear subspaces. Pairing each line with its
translate draws on the hidden bit in Stemmer and Tsfadia's refutation
of the log-star conjecture \cite{st}.

Dharangutte and Sanyal \cite[Theorems~1, 2 and~9]{ds} also give product
bounds that match up to logarithmic factors under their parameter
assumptions. Their lower bound packs the factors independently on
disjoint sets. For the matching upper bound, fixed blocks $X_i$ cover
the domain and may overlap. Each block has a fixed map $\psi_i$ into
the domain of factor $i$. For every target $h$, the same factors supply
functions $g_i$ with $h|_{X_i}=g_i\circ\psi_i$.
In their study of VALG, Zhang et al.\ \cite[Theorem~4.10]{valg}
derive conditional bounds for Cartesian products of VC-one classes with
countable evaluation quotients. Theorem~\ref{t:assemble} evaluates the
factors at one common height and allows constraints on which blocks are
active. For related work on closure properties and learning by components
see \cite{closure,kt}.

In the graph of Alon et al.\ \cite{amsy}, realizable samples are adjacent
when they assign opposite labels to a common point. Our growth bound uses
the number of replacements between samples to measure the expansion of
sets fitted by one predictor. Haussler \cite{haul} packs predictors
separated under a fixed marginal, whereas in Section~\ref{s:pack} we pack
sets of samples that may have different marginals but admit a common
predictor within each set.

Bun et al.\ \cite{stable} use the replicability framework of Impagliazzo
et al.\ \cite{ilps} to amplify privacy. We too have to reduce the additive
error when we increase the sample size, since the error is prescribed
at the new length. For expansion we need a further guarantee, namely
control of the sum of the largest output probabilities over a neighborhood.
The two estimates in Section~\ref{s:transfer} use different averages of
the same deletion procedure.

\section{Preliminaries and sample growth}\label{s:spaces}

We work in the information-theoretic PAC model \cite{valiant,behw}.
Given $n$ independent draws from a distribution $P$ on
$\cX\times\{0,1\}$, a learner may return any binary predictor $g$,
whether or not it belongs to $\cH$. Its risk is
$\ell_P(g)=\Pr_{(z,y)\sim P}\{g(z)\ne y\}$. We call $P$ realizable if
some $h\in\cH$ has risk zero. In that case we ask for $\ell_P(g)\le1/10$.
In the agnostic model $P$ is unrestricted and we ask for
$\ell_P(g)\le\inf_{h\in\cH}\ell_P(h)+1/10$. This includes the case in
which the infimum is zero but no concept attains it. Both guarantees
are to hold with probability at least $9/10$ over the sample and the
learner's randomness.

On a finite or countable domain we allow every distribution. On an
arbitrary domain we consider populations of countable support. Then
risk is a measurable function on the predictor space $\{0,1\}^{\cX}$
with its product $\sigma$-algebra, and the output law averaged over
samples is a countable mixture. The compactness argument in
Lemma~\ref{l:extension} supplies a law for each input. It gives no
measurability guarantee for the dependence of that law on the input,
or for individual predictors on a general Borel space. In particular
our upper bounds do not cover arbitrary nonatomic populations.

\begin{definition}[Privacy and sample complexity]\label{def:cost}
A learner with output laws $Q_x$ is $(\varepsilon,\delta)$-differentially
private \cite{dkmmn,dmns} if, for every ordered pair of inputs
$x,x'\in(\cX\times\{0,1\})^n$ differing in one record and
every measurable event $B$,
\[
             Q_x(B)\le e^\varepsilon Q_{x'}(B)+\delta .
\]
This must hold even when neither input is realizable. Except where
indicated we take $\varepsilon=1$.

For a given schedule $\delta(n)$ we take the least positive $n$ at which
a $(1,\delta(n))$-private learner meets the accuracy requirement, with
value infinity if there is no such $n$. At $\delta(n)=n^{-p}$ we denote
these sample complexities by $M_p$ and $\MP_p$ in the realizable and
agnostic settings, respectively. Our main interest is in $p>1$. We use
$M_0$ for the nonprivate cost and $M_\infty$ for the pure privacy cost
($\delta=0$).
\end{definition}

The dependence of $\delta$ on $n$ matters even when we only want an
upper bound. A learner on $s$ examples can always ignore another $s$,
but it then retains slack $s^{-p}$, a factor of $2^p$ too large.
Whenever we pass from a feasible length to a larger one we will have
to account for the change in slack (Lemma~\ref{l:slack}).

Logarithms are natural unless a base is specified. We suppress the class
when it is clear and use $\lesssim$ and $\asymp$ with absolute constants
unless a subscript or the statement indicates otherwise.

\subsection{Observations, conflict and compatibility}\label{s:count}

In a table of $m$ records we charge $1/m$ for a deletion, whether it
is the first deletion or the last. Leaving a blank in the vacated slot
keeps the denominator fixed. The same convention will let us examine
a single block of a product by blanking out all the other blocks.

\begin{definition}[Observation]\label{def:obs}
An observation $P$ is a subprobability on labeled points whose finite
support lies on the graph of some $h\in\cH$. We put the remaining mass
at a blank symbol $\bot$ on which every predictor incurs zero loss. For
observations $P,Q$ and a predictor $g$ we write
\[
    \ell_P(g)=\sum_z P(z,1-g(z)),\qquad
    \dd(P,Q)=\tfrac12\sum_a |P(a)-Q(a)|,
\]
where $a$ ranges over the labeled points and the blank. A length-$m$
table is an observation whose masses are multiples of $1/m$, and a table
is \emph{full} if it assigns no mass to the blank.
\end{definition}

With the blank included, $\dd$ is total variation, so
$|\ell_P(g)-\ell_Q(g)|\le\dd(P,Q)$. On length-$m$ tables we can match
all common entries and replace the rest. This takes exactly $m\dd(P,Q)$
replacements, the fewest possible, and recovers the distance used for
full samples in Section~\ref{s:flagship}.

\begin{definition}[Growth at radius $r$]\label{def:growth}
For a finite nonempty set $S$ of distinct rational observations and a
nonempty subset $A\subseteq S$, let
\begin{equation}\label{e:conflict}
 c(A)=\frac{1}{|A|}\sum_z\min_{b\in\{0,1\}}\sum_{P\in A} P(z,b),
 \qquad A^r=\{Q\in S:\min_{P\in A}\dd(P,Q)\le r\}.
\end{equation}
For $0<\alpha<1/2$ and $0<r\le1$, the minimum expansion in $S$ and its
supremum over all such $S$ are
\begin{equation}\label{e:S}
 K_\alpha(S,r)=\min_{\substack{\varnothing\ne A\subseteq S\\c(A)\le\alpha}}
                         \frac{|A^r|}{|A|},\qquad
 \G_\alpha(r)=\sup_S K_\alpha(S,r).
\end{equation}
We call $A$ \emph{$\alpha$-compatible} if one predictor has loss at most
$\alpha$ on every $P\in A$. Restricting the minimum to these sets gives
the corresponding growth $\G_\alpha^{\fit}(r)$.
\end{definition}

The two minima agree on what it means to fit a single table. For a
collection, \eqref{e:conflict} counts minority labels after pooling the
tables over a common denominator. A table on which the predictor makes
no mistakes can compensate for a poor fit elsewhere. For example,
take two tables with opposite labels at a point of mass $1/24$ and
the rest of their mass at a common labeled point. Their conflict is
$1/48$. Adding a third table concentrated on the common point lowers it
to $1/72$, below our cutoff of $1/64$. We will often need to pass to
arbitrary subsets, which is why we keep the stronger, hereditary
condition of compatibility.

\begin{lemma}[Iteration]\label{l:iterate}
For $K=K_\alpha(S,r)$ and $0\le b\le\alpha$, the fraction of $S$ on
which a fixed predictor has loss at most $b$ is at most
$K^{-1-\lfloor(\alpha-b)/r\rfloor}$. This remains true for the
compatible-set minimum and for positive weights if both expansion and
the fitted fraction are measured by weight.
\end{lemma}
\begin{proof}
Let $A_0$ be the set fitted to error $b$. Unless it is empty, each of
$A_0,A_1,\ldots$, where $A_{i+1}=A_i^r$, is fitted by the same predictor
to error $b+ir$. For $0\le i\le\lfloor(\alpha-b)/r\rfloor$ every such
step therefore multiplies the mass by at least $K$. The final mass
cannot exceed that of $S$.
\end{proof}

\paragraph{Recovering the VC dimension.}
Fix the unlabeled marginal, including its mass at the blank. The
distinguishing feature of this case is that a \emph{single} random
draw of points can be used to approximate many different labelings.
Writing $\G_\alpha^{=}$ for the resulting growth and $v=\vc(\cH)$, we
claim that
\begin{equation}\label{e:VC}
         1+\sup_{0<r\le1}\frac{\log\G_\alpha^{=}(r)}r
                       \asymp_\alpha 1+v .
\end{equation}

Suppose $1\le v<\infty$. A predictor fitting a fraction $\lambda$ of
$S$ to error $\alpha/2$ gives $\log K_\alpha(S,r)\le
(2r/\alpha)\log(1/\lambda)$ by Lemma~\ref{l:iterate}. It therefore
suffices to find one that fits an $\exp(-O_\alpha(v))$ fraction.

Choose a realizer for each observation. On a draw of $n=\lceil C_\alpha
v\rceil$ points from the common marginal we keep one concept for each
trace, treating all concepts as agreeing at blanks. For a fixed
realizer, the probability that some concept with its trace disagrees
with it on more than $\alpha/2$ mass is at most
\[
       2(2en/v)^v 2^{-\alpha n/4}<1/2
\]
for sufficiently large $C_\alpha$. To verify the estimate, choose one
such concept on the finite support whenever one exists. With conditional
probability at least $1/2$ it disagrees with the realizer at least
$\alpha n/4$ times on an independent draw of size $n$. If we now
independently swap the two points in each pair of corresponding
positions with probability $1/2$, all these disagreements must fall in
the second sample for the trace to agree on the first. For each fixed
trace on the combined draw this costs a factor of at most $2^{-\alpha
n/4}$, and Sauer--Shelah \cite{sauer,shelah} bounds the number of traces
by $(2en/v)^v$. Averaging over the chosen realizers gives a draw for
which the list of at most $(en/v)^v$ representatives fits at least half
of $S$. One representative must fit the required fraction.

For the reverse inequality, place equal mass on $v$ shattered
coordinates and take all their labelings. Given a set $A$ of vertices of
this cube, orient the edges in each coordinate away from the pooled
majority label, breaking ties arbitrarily. Each minority slot changes a
contribution of $+1$ to $-1$, so the sum of outdegree minus indegree
over $A$ is $(1-2c(A))v|A|$. Internal edges cancel, and at most $v$
edges can enter each outside neighbor. Including $A$ itself in the
neighborhood gives $K_\alpha(S,1/v)\ge 2-2\alpha$. The same construction
works on arbitrarily large finite cubes if $v=\infty$, while $v=0$ gives
growth identically one. Both arguments apply to individual fit as well.
The cube uses full tables, so forbidding blanks throughout gives the
same estimate, as required for $g_{=}$ in \eqref{e:intro}.

\subsection{Expansion and its dual}\label{s:pack}

The minimum in \eqref{e:S} can be attained far from a given observation
$x$. If we put more weight on $x$, the minimizing set may move. What
can we infer if the minimum stays small for \emph{every} weighting?

Fix a finite nonempty list $T$ of observations. We allow real masses and
give repeated observations separate indices at distance zero. All
neighborhoods in this subsection are relative to $T$. Write $\mathcal
U_b$ for the nonempty $b$-compatible subsets of $T$, where $0\le b<1/2$.

\begin{definition}[Weighted expansion and packing]\label{def:packing}
For a probability vector $w$ on $T$, write $w(A)=\sum_{x\in A}w_x$.
An $r$-packing is a collection $\mathcal P$ of members of
$\mathcal U_b$ at pairwise distance strictly greater than $r$,
where the distance between sets is the least distance between
their points. Define
\[
 H_b(r)=\sup_w\min_{\substack{A\in\mathcal U_b\\w(A)>0}}
                  \frac{w(A^r)}{w(A)},\qquad
 L_b(r)=\sup_w\left(\max_{\mathcal P}
                    \sum_{A\in\mathcal P} w(A)\right)^{-1}.
\]
\end{definition}

A weighting of the observations certifies a lower bound on $H_b(r)$.
For the upper bound assign a price $\omega_A$ to each compatible set.
At each $x$ compare the total price of sets within distance $r$ with
that of the sets containing $x$. The best such bound is exact.

\begin{theorem}[Duality and packing]\label{t:packing}
For every $r\ge0$ we have
\begin{equation}\label{e:dual}
 H_b(r)=\inf_\omega\max_{x\in T}
             \frac{\sum_{A\in\mathcal U_b:\ x\in A^r}\omega_A}
                  {\sum_{A\in\mathcal U_b:\ x\in A}\omega_A}.
\end{equation}
Here the infimum runs over nonnegative prices with positive
denominators. For $0<r\le b$,
\[
                  H_b(r/2)\le L_b(r)\le H_{b-r}(2r).
\]
\end{theorem}

\begin{proof}
For any prices with ratios at most $K$, clearing denominators in
\eqref{e:dual} and summing against $w_x$ gives
$\sum_A\omega_A(w(A^r)-Kw(A))\le0$. Since the prices cover $T$, some
positively priced set has positive $w$-mass. At least one such set must
have expansion at most $K$.

Conversely, fix $K>H_b(r)$ and consider the matrix with rows
indexed by $x$ and columns by $A$ whose entries are
\[
             \ind_{\{x\in A^r\}}-K\ind_{\{x\in A\}} .
\]
Against every distribution on rows some column has strictly negative
expectation. The minimum over columns is continuous on the compact
simplex, so its maximum is still strictly negative. Finite minimax gives
a distribution on columns with negative expectation in each row. These
probabilities serve as prices, since negativity forces every denominator
to be positive and every ratio to be below $K$.

To relate expansion to packing, fix $w$ and take an $r$-packing of
maximum weight. Its half-radius neighborhoods are disjoint, so the
weighted average of the expansion ratios at radius $r/2$ is at most the
reciprocal of the packed weight. Optimizing over $w$ gives $H_b(r/2)\le
L_b(r)$.

For the other direction we turn the prices for $K>H_{b-r}(2r)$ into a
random partition. Each positively priced set has an independent
exponential clock of rate $\omega_A$, and each point joins the first set
whose $r$-neighborhood contains it. A predictor fitting the set to error
$b-r$ fits the whole resulting cell to error $b$, by the Lipschitz
bound.

For a given $x$, only sets at distance at most $2r$ from $x$ can attract
any part of its $r$-ball. If the first of their clocks belongs to a set
containing $x$, the whole ball joins the same cell. This happens with
probability
\[
       \frac{\sum_{A:\,x\in A}\omega_A}
            {\sum_{A:\,x\in A^{2r}}\omega_A}\ge 1/K .
\]
Keeping from each cell just the points whose balls stay in that cell
gives an $r$-packing of expected weight at least $1/K$, whatever the
choice of $w$. Letting $K$ decrease to $H_{b-r}(2r)$ proves the claim.
\end{proof}

\paragraph{Finite certificates.}
For a finite concept matrix, we can certify the lower bound $H_b(r)\ge
K$ without introducing a variable for each subset. Let $U_g$ consist of
the observations a predictor $g$ fits to error $b$. We seek a common
probability vector $w$ and, for each $g$, a flow in which every $v\in
U_g$ sends $K w_v$ units to points within distance $r$ while each $u\in
T$ receives at most $w_u$ units. By max-flow min-cut, such a flow exists
precisely when $w(A^r)\ge K w(A)$ for all $A\subseteq U_g$. These
finitely many closed inequalities also give attainment of the supremum.
For rational $K$ we may scale a rational solution to obtain integer
flows.

In particular the same $w$ must work for all predictors, although the
routes may depend on $g$. On the learner's side of \eqref{e:dual} it
is the prices that must work simultaneously at all observations.

\subsection{From realizable tables to privacy on all
inputs}\label{s:extension}

One tempting way to use a rule defined only on realizable samples is to
return a default predictor on every other input. A single replacement
can switch between the two branches. Instead we apply the rule to a
uniformly chosen realizable subset. There is always at least one choice,
the empty set, and the number of choices changes by a factor of at most
two under a replacement.

Fix a finite nonempty restriction $F\subseteq\cX$. For each realizable
table $v$ let $Q_v$ be a law on predictors on $F$ with mean loss
$\E_{g\sim Q_v}\ell_v(g)$, counting blanks in the denominator. At
multiplier $b\ge1$ the least additive slack between any two finite
nonnegative measures is
\[
       D_b(Q,Q')=\sum_g[Q(g)-bQ'(g)]_+
                  =\max_B\{Q(B)-bQ'(B)\},
\]
where $[x]_+=\max(x,0)$. The equality follows by taking $B$ to consist
of the positive summands.

\begin{lemma}[Privacy extension and compactness]\label{l:extension}
On a finite restriction $F$, suppose that on all realizable length-$m$
tables, blanks allowed, the laws $Q_v$ have mean loss at most $\xi$ and
satisfy $D_b(Q_v,Q_w)\le\sigma$ for every ordered pair one edit apart. If
$m\ge512$ and $3b\xi+\sigma\le1/128$, then for each $n>m$ there is a
realizable PAC learner on $F$ with privacy multiplier $1+(4b-1)m/n$ and
slack $m\sigma/n$ on all inputs. For $b\le6$ it suffices to take
$\xi,\sigma\le\rho_0=1/4096$, in which case $n=16m$ brings the multiplier
below $e$.

In either the realizable or the agnostic model, if every nonempty finite
restriction admits a learner with the same length and privacy parameters,
so does $\cH$ for countably supported populations.
\end{lemma}

\begin{proof}
Draw $m$ positions uniformly without replacement from the $n$ records
on $F$. Among the subsets of these positions on which the labels are
jointly realizable, choose one uniformly, fill the other slots with
blanks and use the law of the resulting table.

First condition on the $m$ positions and suppose one record changes.
Project the chosen subset onto the $m-1$ common positions. A realizable
subset $I$ of these always has one completion (omit the edited position)
and sometimes two. This explains both factors of two in the comparison
of the projection laws $\mu,\mu'$ below. One comes from the number of
completions of $I$, the other from the normalizing sum over all $I$.

Given $I$, any two completions on opposite sides yield tables at most
one edit apart. Writing $Q_I,Q'_I$ for the corresponding conditional
mixtures, we can compare these mixtures while still averaging with
respect to $\mu$. For every event $B$ this gives
\[
   \sum_I\mu(I)Q_I(B)
   \le b\sum_I\mu(I)Q'_I(B)+\sigma
   \le 4b\sum_I\mu'(I)Q'_I(B)+\sigma .
\]
The advantage of postponing the comparison of projections is that the
factor four never multiplies the additive slack.

Now average over the choice of positions. The following calculation
works for any inner rule of multiplier $B$ and slack $\Delta$. On two
length-$n$ inputs differing at one position, first draw $m-1$ common
positions uniformly.
With probability $z=m/n$ complete the sample using the edited position,
and otherwise append a uniformly random remaining common record. This
gives a uniform subsample on either input, and we can apply the same
random permutation in all three cases. Conditional on the first $m-1$
positions, write $u_1,u_2$ for the probabilities of an event under the
two edited completions and $w$ for its probability under the common
completion. Since $u_1\le B\min(u_2,w)+\Delta$, the difference between
the two mixture probabilities satisfies
\[
 z(u_1-u_2)\le z(B-1)\min(u_2,w)+z\Delta
              \le z(B-1)((1-z)w+zu_2)+z\Delta .
\]
After averaging, the multiplier is $1+z(B-1)$ and the slack is
$z\Delta$. Substituting $B=4b$ and $\Delta=\sigma$ gives the claimed
parameters for our restriction rule.

For accuracy the random restriction has a much simpler law. On a
realizable sample every subset qualifies, so each of the $m$
positions is retained independently with probability $1/2$. By
Chebyshev's inequality we retain fewer than $m/3$ records with
probability at most $9/m$. Conditional on any fixed set of at least
$m/3$ retained positions, their records are still independent draws and
their expected empirical error is at most $3\xi$.

To pass to population error, we replace one retained record by a fresh
draw and test the resulting predictor on the old record. This test has
expectation equal to the expected population error, since the predictor
has its original law and is independent of the test record. Comparing
the two predictors on the event of misclassifying the old record and
averaging over the retained positions bounds this expectation by
$3b\xi+\sigma$. Including the chance of retaining too few records,
Markov's inequality gives total failure probability at most
$9/m+10(3b\xi+\sigma)<1/10$.

It remains to pass from finite restrictions to $\cX$. Even when two
finite restrictions overlap, their learners may have quite different
output laws on the overlap. We therefore impose consistency on unknown
marginals. For each length-$n$ input $x$ and finite $F\subseteq\cX$
introduce a
marginal law $Q_{x,F}$ on $\{0,1\}^F$. In the compact product of these
finite-dimensional simplices impose the following closed conditions.
\begin{enumerate}
\item The marginals for a given input agree under restriction
      from $F'$ to $F$ whenever $F\subseteq F'$.
\item The privacy inequalities hold on every cylinder event
      determined by a finite $F$.
\item For each finitely supported distribution under consideration,
      the failure probability is at most $1/10$.
\end{enumerate}
For a finitely supported distribution, the last requirement is linear in
finitely many marginals because only finitely many input tables and
output labelings on the support occur. Any finite collection of the
conditions involves just finitely many domain points, including those
appearing in the inputs. A learner on their union satisfies the
collection, and compactness gives marginals satisfying all the
conditions at once.

Kolmogorov's extension theorem now gives an output law $Q_x$ on the
product $\sigma$-algebra for each input. For a fixed adjacent pair, the
events on which the privacy inequality holds form a monotone class
containing the cylinder algebra. Thus every measurable event satisfies
the inequality.

For a countably supported population $P$, let $P_j$ be its normalized
restriction to the first $j$ atoms and put
$\eta_j=\|P_j-P\|_{\rm TV}$. This restriction preserves realizability
when required. Since each predictor's risk changes by at most $\eta_j$,
so does the infimum over $\cH$, giving a uniform bound of $2\eta_j$ on
the change in excess risk. The input laws differ in total variation by
at most $n\eta_j$. Consequently, for any $\gamma>0$ and
$2\eta_j<\gamma$, the probability under $P$ of error (or excess error)
above $1/10+\gamma$ is at most $1/10+n\eta_j$. Sending $j\to\infty$ and
then $\gamma\downarrow0$ gives the claim by continuity from below.
In particular, lower bounds against all learners can already be
witnessed on finite restrictions, at the same fixed length and privacy
parameters.
\end{proof}

\section{From privacy to stability on a ball}\label{s:transfer}

Fix a finite list of observations on a finite domain. Suppose that
each $P$ has a law $Q_P$ supported on predictors of loss at most
$\xi$. For each predictor $g$ and level $t>0$, the set
$A_{g,t}=\{P:Q_P(g)\ge t\}$ is $\xi$-compatible whenever nonempty.
How often does $P$ occur in the enlarged sets? With
$\varnothing^r=\varnothing$, integrating in $t$ gives
\[
 \sum_g\int_0^1\ind_{\{P\in A_{g,t}^r\}}\,dt
       =\sum_g\max_{\dd(P,P')\le r}Q_{P'}(g).
\]
At radius zero this is one. A bound at positive radius will thus give
an upper bound on expansion (Section~\ref{s:ordinary}). Even at one
edit, ordinary approximate privacy gives little control of the sum,
since a different $P'$ may realize each maximum.

Two observations at distance $r$ agree on a submeasure of mass $1-r$.
We will compare their output laws on this common part. The crucial
estimate bounds the total probability lost to deletion when the
deleted mass may depend on the output. How we average over deletion
depths will depend on whether we want to control the entire ball or
just two adjacent tables.

Fix a finite nonempty $F\subseteq\cX$ on which a learner for the
realizable problem uses $s$ examples and has privacy multiplier $e$ and
slack $\delta_0\in[0,1/s]$ on all inputs. The total slack over $s$
positions and the radius to which we can afford deletions will be
denoted by
\[
 D=s\delta_0,\qquad
 R=\begin{cases}
      1& D=0,\\
      \min\{1,(1+\log(1/D))/(40s)\}&0<D\le1.
    \end{cases}
\]
Here $D$ is the price of summing the additive error over the $s$
positions. Along a deletion of mass $t$ this price will grow by a
factor exponential in $st$, which explains the logarithm in $R$.
Throughout Lemma~\ref{l:prior} and Theorem~\ref{t:ball} constants may
depend on the target error $0<\xi<1/2$ alone.

\begin{lemma}[Common prior]\label{l:prior}
Suppose that $\delta_0\le e^{-2s}$ or $s=1$. There is a probability
law $\pi$ on predictions on $F$ such that
\[
   \pi\{g:\ell_P(g)\le \xi\}\ge e^{-Cs}
   \qquad\text{for every realizable observation $P$ on $F$}.
\]
There are also probability laws $Q_P$ of mean loss at most $\xi$
satisfying $Q_P(g)\le e^{Cs\dd(P,P')}Q_{P'}(g)$ for all such $P,P'$ and
all $g$. If the same $s,\delta_0$ work on every finite nonempty
restriction, then $M_\infty(\cH)\lesssim s$.
\end{lemma}
\begin{proof}
For $s=1$ we can construct the prior without using privacy. If two
concepts agreed at one point and disagreed at another, giving the points
masses $4/5$ and $1/5$, respectively, would defeat any learner on one
example. With a uniform choice between the two targets, observing the
first point leaves the second label fair, so the average failure
probability would be at least $2/5$. Thus distinct concepts disagree
everywhere and there are at most two of them. A uniform draw from this
class gives a law $\pi_0$ that fits any realizable observation exactly
with probability at least $1/2$.

For $s>1$ take as $\pi_0$ the law of the learner on a single fixed input
$X_0$. To estimate its mass on $B_P=\{g:\ell_P(g)\le1/3\}$, complete $P$
to a realizable population by assigning its blank mass to any point
labeled by a realizer. Since at most $s$ replacements take $X_0$ to any
given input $X$ of length $s$, privacy gives
\[
   \Pr\{\text{output on $X$ lies in }B_P\}
       \le e^s\pi_0(B_P)+\delta_0\sum_{j=0}^{s-1}e^j .
\]
Averaging over $X$ drawn from the completed population makes the left
side at least $0.9$ by the PAC guarantee. The assumption on $\delta_0$
now yields
\[
      \pi_0(B_P)\ge e^{-s}\big(0.9-\delta_0(e^s-1)/(e-1)\big)
                 \ge 0.5 e^{-s}.
\]

The small probability $0.5e^{-s}$ is enough because it is uniform
over all reweightings of $P$. Let $\pi$ be the law of the majority of
$T$ independent draws from $\pi_0$, with ties broken in favor of zero.
The draws themselves never see $P$. In analyzing them, after each draw
multiply the weight of each mistake by $3/2$, leave blanks unchanged
and normalize before assessing the next draw. As long as each draw has
error at most $2/5$ on the current
observation, the unnormalized total grows by at most a factor $1.2$ per
round. Each majority mistake has gained a factor at least $(3/2)^{T/2}$,
giving majority loss at most $(1.2/\sqrt{3/2})^T$. Choose $T$ so this is
at most $\xi$. Since all the reweightings preserve realizability, the
conditional chance of success at each round is at least $0.5e^{-s}$,
giving prior mass at least $(0.5e^{-s})^T\ge e^{-Cs}$.

To turn this mass guarantee into a law of small mean loss, use the prior
with tolerance $\xi/4$ and tilt it toward accurate predictions by setting
\[
     Q_P(g)=\frac{\pi(g)e^{-As\ell_P(g)}}
                     {\sum_h\pi(h)e^{-As\ell_P(h)}}.
\]
The denominator receives enough weight from predictions of loss at most
$\xi/4$ to give $Q_P\{\ell_P>\xi/2\}\le e^{Cs-As\xi/4}$. Taking $A$
sufficiently large gives mean loss at most $\xi$. Because loss is
$1$-Lipschitz, replacing $P$ by $P'$ changes each weight and hence their
sum by a factor of at most $\exp(As\dd(P,P'))$. Combining the two
factors gives the claimed comparison after increasing $C$.

The same tilt makes sense on any empirical law, even if the labels are
arbitrary. With $\xi<0.01/e$ and $n=\lceil2As\rceil$ the comparison gives
pure privacy, while on realizable samples the replacement argument in the
proof of
Lemma~\ref{l:extension} bounds expected population loss by $e\xi$.
Markov's inequality gives the required confidence. Since the same length
works on every finite restriction under the stated hypothesis,
the compactness assertion of Lemma~\ref{l:extension} proves the bound on
$\cX$.
\end{proof}

The common prior argument used all $s$ replacements at once. For
general $\delta_0\le1/s$ we restrict comparisons to a ball of radius
proportional to $R$. If we only compare observations one edit apart,
we can spend the remaining radius on reducing the slack.

\begin{theorem}[Two forms of stability]\label{t:ball}
Under the assumptions of this section the following statements hold
on the realizable observations on $F$.
\begin{enumerate}
\item There is a family of probability laws $Q_P$
supported on $\{g:\ell_P(g)\le \xi\}$ such that, simultaneously for
every center $P$ and every $0\le r\le c R$,
\begin{equation}\label{e:ball}
 \sum_g\sup_{\dd(P,P')\le r}Q_{P'}(g)\le e^{C sr},\qquad
 \sum_g\inf_{\dd(P,P')\le r}Q_{P'}(g)\ge e^{-C sr}.
\end{equation}
\item For every $0<\theta\le1$ and $m$ with $m\theta\ge C s$,
there are probability laws $q_P$ of mean loss at most $\xi$ satisfying
\begin{equation}\label{e:edge}
   D_{\exp(\theta)}(q_P,q_Q)
        \le C\,\frac Dm\, e^{-c\theta m R}
            \qquad(\dd(P,Q)\le1/m).
\end{equation}
\end{enumerate}
\end{theorem}

\subsection{A uniform bound on the effect of deletions}

Consider deleting a mass $w$ from $P$. Renormalizing what remains
would change the sampling probability of every surviving point. We
put the deleted mass at one fixed coordinate of $F$ instead. Reserving
some probability there in advance bounds the change of measure along
\emph{every} deletion path by the same factor. This will let us add
privacy errors under a single sampling law, even though different
outputs may call for different paths.

Call the reserved coordinate the anchor. For now fix a guess for its
label and denote the labeled point by $a$. Including the blank, we
have $|P|=1$. For $U\le P$, let $\bar U$ denote the restriction to
nonblanks and $\mu_U$ the output law on $s$ independent draws from
\[
       H_U=q\bar U+(1-q|\bar U|)\delta_a,\qquad q=3/10.
\]
The choice $q=3/10$ leaves at least $7/10$ of the mass at the anchor
and ensures that error $1/10$ under $H_P$ implies error at most $1/3$
under $P$. A wrong guess may make $H_U$ unrealizable. Both guesses
are covered by the privacy guarantee, and we use accuracy only for
a guess consistent with a realizer of $P$.

For each predictor we keep the least probability it receives after a
deletion of mass at most $t$, allowing for the multiplicative change due
to the deletion. With
\[
               k=q/(1-q),\qquad \lambda=(e-1)k,\qquad b=ek,
\]
the resulting subprobability measure is
\[
 V_P^t(g)=\min_{0\le U\le P,\ 1-|U|\le t}
             e^{\lambda s(1-|U|)}\mu_U(g) \qquad(0\le t\le1).
\]
The minimum exists by continuity of the polynomial $\mu_U(g)$ on a
compact set. As $t$ increases the feasible set grows from $\{P\}$, so
$V_P^t(g)$ decreases weakly from $\mu_P(g)$. We will prove
\begin{align}
 \sum_g(\mu_P(g)-V_P^t(g))&\le q D e^{bst},\label{e:retain}\\
 V_P^t(g)&\le e^{bsr}V_Q^{t-r}(g)
                 \quad(\dd(P,Q)\le r\le t),\label{e:translate}\\
 D_{\exp(bsr)}(\mu_P,\mu_Q)&\le qD r e^{bsr}
                      \quad(\dd(P,Q)\le r).\label{e:ordinary}
\end{align}
While the first bound controls the cost of taking a separate minimum for
each $g$, the second lets us compare nearby observations by spending $r$
of the available deletion mass. For the last bound we can use a common
deletion for all outputs, which saves an extra factor of $r$.

Write $A_g(X)$ for the probability of output $g$ on input $X$. Fix a
position $j$ and a nonblank symbol $i$. The part of the comparison with
the anchor that must be paid for out of the additive error is
\[
 G_{ji}(U,g)=
  \E_{X_{-j}\sim H_U^{s-1}}\!
   \left(\left[A_g(X_{j\leftarrow i})
                -e A_g(X_{j\leftarrow a})\right]_+\right).
\]
For each fixed choice of the other entries, privacy bounds the sum
of the positive parts by $\delta_0$. Averaging gives
$\sum_g G_{ji}(U,g)\le\delta_0$. Set $G_{j,\mathrm{blank}}=0$.

Delete $W\le P$ of mass $w$ along $P_v=P-vW$, $0\le v\le1$.
Only the anchor can gain mass, and its gain is at most $qvw$ on a base
of at least $1-q$. Hence $H_{P_v}\le(1+kvw)H_P$ pointwise. Applying
this inequality to the $s-1$ draws in the expectation above gives
$G_{ji}(P_v,g)\le e^{ksvw}G_{ji}(P,g)$. Taking the positive part
\emph{inside} the expectation matters here, since the change of
measure bounds integrals of nonnegative functions.

Let $B_{ji}(v,g)$ be the output probability of $g$ with entry $j$ fixed
at $i$ and the others drawn independently from $H_{P_v}$. The reserve at
the anchor ensures that $B_{ja}(v,g)\le\mu_{P_v}(g)/(1-q)$.
Differentiating the product law one factor at a time gives
\[
 -\frac{d}{dv}\mu_{P_v}(g)
    =q\sum_{j,i\ne\mathrm{blank}} W_i
                 \bigl(B_{ji}(v,g)-B_{ja}(v,g)\bigr).
\]
We split each difference into $B_{ji}-eB_{ja}$, bounded above by
$G_{ji}(P_v,g)$, and $(e-1)B_{ja}$, bounded by
$(e-1)\mu_{P_v}(g)/(1-q)$. Returning to the original sampling law in the
first term yields
\[
 -\frac{d}{dv}\mu_{P_v}(g)
 \le\lambda s w\mu_{P_v}(g)
              +q e^{ksvw}\sum_{j,i}W_iG_{ji}(P,g).
\]
Multiplying by $e^{\lambda svw}$ absorbs the term proportional to
$\mu_{P_v}(g)$ into the derivative. Since $k+\lambda=b$, integration
from zero to one gives
\[
 \mu_P(g)\le e^{\lambda s w}\mu_{P-W}(g)
           +q e^{bsw}\sum_{j,i} W_i G_{ji}(P,g).
\]

Now let $W=W^{(g)}$ attain the minimum in $V_P^t(g)$, so the first
term is exactly $V_P^t(g)$. In the remainder, $G_{ji}(P,g)$ is already
evaluated at the original law. We may thus discard the direction of
deletion by using $W_i^{(g)}\le P_i$ \emph{before} summing over $g$,
replacing a mass of at most $t$ by one of total mass one. This gives
\[
 \sum_g(\mu_P(g)-V_P^t(g))
 \le q e^{bst}\sum_{j,i}P_i\sum_gG_{ji}(P,g)
 \le q e^{bst}s\delta_0 .
\]
This proves \eqref{e:retain}. To obtain \eqref{e:ordinary} we can take
the same $W=P-P\wedge Q$ for every $g$, where $\wedge$ denotes
coordinatewise minimum. Retaining $W_i$ in the sum and using
$\sum_i W_i=\dd(P,Q)\le r$ bounds the contribution of the remainders by $q
e^{bsr}sr\delta_0$. Applying the anchor comparison from $Q$ to the
common part gives $\mu_{P\wedge Q}\le e^{ksr}\mu_Q$, as required.

For \eqref{e:translate} we need to compare two minima. Any submeasure
$U\le Q$ with $1-|U|\le t-r$ can be made admissible for $V_P^t$ by
passing to $P\wedge U$, since at most $r$ further mass is lost. Using
$\mu_{P\wedge U}\le e^{ksr}\mu_U$ we obtain
\[
 V_P^t(g)\le e^{\lambda s(1-|U|+r)}e^{ksr}\mu_U(g).
\]
Minimizing over $U$ gives the desired comparison.

Average the two measures $\mu_P,V_P^t$ over the guesses for the anchor
label, keeping the minimum inside each branch. All three bounds survive
by linearity or convexity. On a branch for which $H_P$ is realizable,
$\ell_{H_P}(g)\ge q\ell_P(g)$ implies that $\mu_P$ puts mass at least
$0.9$ on predictions of loss at most $1/3$ under $P$. For $0<D\le1$
and $t\le R$, \eqref{e:retain} removes from this branch at most
\[
         qD e^{bst}\le q e^{b/40}D^{1-b/40}<0.32.
\]
For $D=0$ we lose no mass. Even allowing the other guess to contribute
nothing, the averaged $V_P^t$ therefore retains at least
$(0.9-0.32)/2=0.29$ mass on predictions of loss at most $1/3$.

\subsection{Averaging over deletion depths}

The shift from $t$ to $t-r$ in \eqref{e:translate} is harmless in
the interior of an integral over $t$. Only two intervals of length $r$
will remain at the ends. For the ball estimate take
$W_P=(2/R)\int_{R/2}^R V_P^t\,dt$. For $\dd(P,Q)\le r\le R/2$ the
integral at $Q$ is bounded by $e^{bsr}$ times the integral at $P$ over
$[R/2-r,R-r]$. In the reverse direction we integrate the comparison from
$P$ to $Q$ over $[R/2+r,R]$. Each interval added or lost at $P$ has
length $r$ and integrand bounded by $\mu_P$, giving
\[
 e^{-bsr}[W_P(g)-2r\mu_P(g)/R]_+
 \le W_Q(g)\le e^{bsr}(W_P(g)+2r\mu_P(g)/R).
\]
Both error terms now involve only the center $P$. We may therefore
choose a different neighbor $Q$ for every $g$.

A hard cutoff at loss $1/3$ could discard all of the retained mass
after an arbitrarily small edit. Multiply $W_P(g)$ instead by a function
of $\ell_P(g)$ equal to one up to $1/3$, zero from $2/5$ on and linear
in between. The resulting $U_P$ has mass $M_P\ge0.29$. The slope of
the transition is $-15$, so the two endpoint errors and the change
in the cutoff together cost $h=2r/R+15r$ in the following bounds
\[
 \sum_g\sup_Q U_Q(g)\le e^{bsr}(M_P+h),\qquad
 \sum_g\inf_Q U_Q(g)\ge e^{-bsr}(M_P-h).
\]
The same bounds enclose every neighboring normalizing constant. For
$r\le cR$ with $c$ small we have $h\le M_P/2$, and $1/R\le40s$ gives
$h=O(sr)$. The ratio between the upper and lower estimates is therefore
at most $e^{Csr}$, which yields \eqref{e:ball} at error $2/5$ after
normalization.

Apply the rule repeatedly with the reweighting of
Lemma~\ref{l:prior}, taking $T$ large enough that
$(1.2/\sqrt{3/2})^T\le \xi$. At a fixed history of predictions, including
a history of probability zero on one side, the same function $f$ with
values in $[1,A]$, $A=(3/2)^T$, reweights both observations.
Indeed, if the normalizing sums are $Z_P\ge Z_Q$, the positive part of
$fP/Z_P-fQ/Z_Q$ is at most $f[P-Q]_+/Z_P$ pointwise. Summing shows
that the total variation distance grows by at most a factor $A$.

For $r\le cR/A$ we may apply the conditional comparison at radius $Ar$
after each history. Bounding the supremum of the joint probability by
the product of conditional suprema, then summing backwards from the last
prediction, gives the upper bound $e^{CTAsr}$. Conditional infima give
the lower bound $e^{-CTAsr}$ in the same way. Grouping histories by
their majority only decreases the sum of suprema and increases the sum
of infima, proving the first part of Theorem~\ref{t:ball}.

\paragraph{One edit.}
For the second assertion of Theorem~\ref{t:ball} we know the edit
distance in advance. On a grid of depths spaced by this distance,
\eqref{e:translate} pairs each positive depth with its predecessor.
Depth zero has no predecessor. We would like to give it very little
weight, but shifting the other weights by one place must cost at most
a small fraction of the log multiplier $\theta$.

Allowing for $T$ rounds of reweighting, take spacing $h=(3/2)^T/m$,
put $J=\lfloor R/h\rfloor$ and set $\zeta=\theta/C_0$. The useful
choice is to make the \emph{cumulative} weight through depth $jh$
equal to $e^{j\zeta}$. Thus $W_P$ now denotes the weighted average
of $V_P^{jh}$ for $0\le j\le J$ with weights
\[
       a_0=1,\qquad a_j=(e^\zeta-1)e^{(j-1)\zeta}\quad(j\ge1),
       \qquad \sum_{j=0}^J a_j=e^{J\zeta}.
\]
When $\dd(P,Q)\le h$, compare depth zero by \eqref{e:ordinary} and each
depth $jh$ for $j>0$ with $(j-1)h$ by \eqref{e:translate}. The first two
weights on the left both contribute to depth zero on the right. Since
$a_0+a_1=e^\zeta a_0$ and $a_{j+1}=e^\zeta a_j$ for $j\ge1$, every event
$B_0$ satisfies
\[
 W_P(B_0)\le B W_Q(B_0)+E,\qquad
 B=e^{\zeta+bsh},\qquad E=e^{-J\zeta}qD h e^{bsh}.
\]
The same estimate holds for $J=0$ by \eqref{e:ordinary} alone. Applying
the reverse inequality to the whole output space and using the lower
bound $0.29$ on both masses gives $|W_Q|/|W_P|\le B+E/0.29$, so the
normalized laws have multiplier $B(B+E/0.29)$ and slack $E/0.29$.

Normalization still leaves open the possibility of a poor prediction.
In each round draw $k_0$ independent candidates and select among them
with weights $e^{-A_0\ell_P(g)}$ on the
current reweighted observation $P$. The probability of seeing no
candidate of loss at most $1/3$ is at most $0.71^{k_0}$. Otherwise the
probability of selecting one of loss above $2/5$ is at most
$k_0e^{-A_0/15}$. We choose $T$ first so that success in every round
implies majority loss at most $\xi/2$, then choose $k_0,A_0$ to make
$0.71^{k_0}+k_0e^{-A_0/15}\le \xi/(2T)$. A union bound gives mean loss at
most $\xi$.

For original observations at distance at most $1/m$, the reweighted laws
remain within $h$ at each fixed history. Conditional on a common list of
candidates, the score and normalizing constant in the selection step
each contribute at most $A_0 h$ to the log multiplier. Including the
cost of drawing the candidates, we can therefore bound the log
multiplier over all rounds by
\[
             T\bigl(k_0\log(B(B+E/0.29))+2A_0 h\bigr).
\]
Integrating these conditional comparisons backwards multiplies each
additive error by at most the product of the preceding multipliers. As
long as the displayed expression is at most one, the total slack is
therefore at most $eTk_0E/0.29$.

At this point $T,k_0,A_0$ depend only on $\xi$. Since $D\le1$, the log
multiplier is $O_\xi(\theta/C_0+s/m)$ for $sh\le1$. Choose $C_0$ first,
then the constant in $m\theta\ge Cs$, to make this at most $\theta$.
Finally $J\ge R/h-1$ gives $E\le C(D/m)\exp(-c\theta mR)$, proving
\eqref{e:edge}.
\hfill$\square$

\subsection{Changing the sample size}\label{s:comparison}

Suppose a learner is available at length $s$ and we want one at
length $n\gg s$. Lemma~\ref{l:extension} suggests working with
$m=\lfloor n/16\rfloor$ positions. We shall aim for slack $\delta(32m)$
on the resulting tables, leaving the rounding of $n$ immaterial since
$16m\le n\le32m$ for $m\ge1$.

\begin{lemma}[Slack reduction at larger sample sizes]\label{l:slack}
Let $\delta(n)=n^{-p}$ with $1\le p<\infty$, or let $\delta$ vanish
identically. Suppose $s$ is feasible for realizable learning under this
schedule. For every $0<\xi<1/2$ and $m\ge C_\xi s$, each finite restriction
admits output laws on its realizable length-$m$ tables, including blanks,
with
\begin{equation}\label{e:change}
  \E_{g\sim Q_v}\ell_v(g)\le \xi,\qquad
  D_{5/4}(Q_v,Q_w)\le\delta(32m)
       \quad\text{if }\dd(v,w)\le 1/m .
\end{equation}
Consequently every $n\ge Cs$ is feasible under the same schedule. Neither
$C_\xi$ nor $C$ depends on $p$.
\end{lemma}
\begin{proof}
For $s=1$ or $\delta(s)\le e^{-2s}$,
the laws in Lemma~\ref{l:prior} already have zero slack and multiplier
$e^{O_\xi(s/m)}\le5/4$.

In the remaining case take $\theta=\log(5/4)$ in \eqref{e:edge} and
write $w=m/s$, $x=(p-1)\log s$. Since $0\le x<2s$, the exponential
factor has exponent $-c_\xi mR=-c_\xi w(1+x)/40$. Compare this with the
logarithm of the ratio of the prefactor $D/m$ to the required slack,
\[
 \log\frac{s\delta(s)}{m\delta(32m)}
    =\log 32+x\,\frac{\log(32w)}{\log s}.
\]
Since $\log s\ge\log 2$, the coefficient of $x$ here grows only as
$O(\log(ew))$. Taking $w$ sufficiently large makes $c_\xi w/40$ dominate
both this coefficient and the constant term, including the logarithm
of the constant in \eqref{e:edge}. The choice works even at $x=0$
and is independent of $p$.

Taking $\xi=\rho_0$ and $m=\lfloor n/16\rfloor$ in Lemma~\ref{l:extension}
gives a learner at every $n\ge Cs$. The inequality $16m\le n$ brings the
multiplier below $e$ by subsampling, while $n\le32m$ ensures that the
slack is at most $\delta(n)$.
\end{proof}

\subsection{From realizable to agnostic learning}\label{s:ag}

\begin{proposition}[Realizable-to-agnostic equivalence]\label{p:agnostic}
At the accuracy and confidence of Section~\ref{s:spaces},
$\MP_p(\cH)\asymp M_p(\cH)$ with absolute constants uniformly for $1\le
p\le\infty$.
\end{proposition}
\begin{proof}
The relabeling method of Beimel, Nissim and Stemmer \cite{relabel}
and its extensions \cite{closure,lwy} let us replace the observed
labels by a trace of $\cH$ with nearly optimal empirical loss. The VC
bound will then control the population loss of \emph{any} concept
extending that trace. The released predictor, however, may lie
outside $\cH$. Here privacy has a second use. It will let us show that
the predictor's agreement with the trace persists on fresh examples.

If length $s$ works for realizable learning, then $v=\vc(\cH)\le Cs$ by
the following elementary argument. On any $d\ge1$ shattered points we
give the points equal mass and choose their labels independently and
uniformly. Each unseen label remains fair, forcing expected loss at
least $(1-1/d)^s/2$. As the PAC guarantee gives expected loss at most
$0.19$, every such $d$ is $O(s)$.

On a finite restriction take $m=\lceil Cs\rceil$ with $C$ sufficiently
large that Lemma~\ref{l:slack} gives laws of mean loss at most
$10^{-6}$ with multiplier $5/4$ and slack
$\Delta\le\min\{10^{-6},\delta(16m)\}$. From $16m$ labeled records we
draw a uniform subsample of size $m$. We assign each realizable trace on
its points weight $\exp(-\#\mathrm{mistakes}/4)$, counting mistakes
against the observed labels. Having drawn a trace proportionally to
these weights, we relabel the subsample accordingly and release only a
predictor $g$ drawn from the law of the resulting table.

A replacement can create or destroy traces. As in
Lemma~\ref{l:extension}, group the possibilities on adjacent subsamples
$X,X'$ by what survives the edit, here the restriction $\tau$ of a
trace to the other $m-1$ positions. If $\tau$ makes
$j$ mistakes there, its one or two extensions on either input have total
weight between $e^{-(j+1)/4}$ and $2e^{-j/4}$. As both this weight and
the normalizing sum vary by at most a factor $2e^{1/4}$, the group
probabilities $p_X(\tau)$ and $p_{X'}(\tau)$ compare within $4e^{1/2}$.

Every completion of $\tau$ on $X$ gives a relabeled table within one
edit of every completion on $X'$. Averaging over the two choices of
completion and denoting the conditional output laws by $Q_{X,\tau}$ and
$Q_{X',\tau}$, we obtain for every event $B$
\[
\begin{aligned}
 \sum_\tau p_X(\tau)Q_{X,\tau}(B)
 &\le \tfrac54\sum_\tau p_X(\tau)Q_{X',\tau}(B)+\Delta\\
 &\le 5e^{1/2}\sum_\tau p_{X'}(\tau)Q_{X',\tau}(B)+\Delta.
\end{aligned}
\]
The order of the two comparisons keeps $\Delta$ out of the factor
$4e^{1/2}$. Since $5e^{1/2}<9$, subsampling brings the multiplier down
to at most $1+8/16<e$ and the slack to at most $\Delta/16\le\delta(16m)$.

For the accuracy calculation the subsample consists of $m$ independent
draws. If $\Pi(l)$ denotes the
largest number of traces on $l$ inputs, Sauer--Shelah
\cite{sauer,shelah} and $v=O(s)$ allow us to make $\log\Pi(2m)/m$
arbitrarily small by increasing $C$.

With probability at least $1-4\Pi(2m)e^{-(0.005)^2m/2}$ all empirical
losses in $\cH$ are within $0.01$ of their population values. For if
there is a violating concept, choosing one before taking an independent
second sample gives probability at least $1/2$ that its loss there is
within $0.005$ of its population loss. The two empirical losses would
then differ by more than $0.005$. Swapping the members of each pair
independently with probability $1/2$ lets us bound this event by
Hoeffding's inequality for each of the at most $\Pi(2m)$ traces on the
combined sample.

A trace whose empirical loss exceeds the minimum by more than $0.02$
receives at most $e^{-0.005m}$ times the weight of a minimizer. Summing
over the $\Pi(m)$ possible traces and adding the preceding deviation
probability costs at most $0.02$ for large $C$. On the complementary
event every concept realizing the selected trace has excess population
loss at most $0.01+0.02+0.01=0.04$. The mean loss guarantee and Markov's
inequality also ensure that $g$ disagrees with this trace on at most
$10^{-4}m$ training positions except with probability $0.01$.

\paragraph{Agreement off the sample.}
We must rule out a concept agreeing with $g$ on all but $10^{-4}m$
training positions and disagreeing on more than $0.05$ of the
population. If one exists, fix it before drawing $m$ fresh records.
With probability at least $1/2$ it then disagrees with $g$ on more
than $0.025m$ fresh positions. Pair the two samples. Given the pairs,
the event of interest would put almost all disagreements on the fresh
side, even though the learner has limited information about which side
is which.

More precisely, assign the training side of each pair by an independent
fair sign $\epsilon_i$. Reveal the predictor $g$ of the inner rule
first, then the signs in order. Conditional on the history
$H_i=(g,\epsilon_1,\ldots,\epsilon_{i-1})$, either sign could now
have probability less than $1/10$. Measure the deficit by
\[
 d_i=\max_{j=\pm1}\left[1-10\Pr(\epsilon_i=j\mid H_i)\right]_+ .
\]
Coupling all signs except $\epsilon_i$ identically leaves at most one
edit in the training sample. Thus the laws $P_+,P_-$ of $H_i$
conditional on $\epsilon_i=+1,-1$ compare with multiplier $9$ and slack
$\Delta$. Under their equal mixture Bayes' rule gives
\[
  \E\left(\big[1-10\Pr(\epsilon_i=+1\mid H_i)\big]_+\right)
       =\tfrac12\sum_z[P_-(z)-9P_+(z)]_+\le\Delta/2 .
\]
Interchanging the signs and adding yields $\E d_i\le\Delta$. Thus
$\sum_i d_i>0.0125m$ has probability at most $80\Delta$. The
deficits refer only to the released predictor and the signs. We
will pay this probability once, even when comparing $g$ with every
trace on the pairs.

Fix a trace on the $2m$ points of the pairs. Let $K_i$ count its
disagreements with $g$ on pair
$i$, and let $X_i$ indicate disagreement on the training side. When
$K_i=1$, the disagreeing side is chosen with conditional probability at
least $(1-d_i)/10$. The other two cases are deterministic, giving
$p_i=\E[X_i\mid H_i]\ge(K_i-d_i)/10$ in all cases. Outside the
exceptional event, more than $0.025m$ fresh disagreements would force
$\sum_i p_i\ge 0.00125m$, even though we are looking for a trace with
$\sum_i X_i\le10^{-4}m$.

In estimating this tail we keep the pairs fixed. Conditioning further
on the total deficit could bias the unrevealed signs. Instead, from
$\E[e^{-X_i}\mid H_i]=1-(1-e^{-1})p_i$ and successive conditioning we
obtain
\[
       \E\exp\left(\sum_i((1-e^{-1})p_i-X_i)\right)\le1 .
\]
Whenever $\sum_i p_i\ge 0.00125m$ but $\sum_i X_i\le10^{-4}m$, the
exponent exceeds $0.0006m$. By Markov's inequality this joint event has
probability at most $e^{-0.0006m}$ for each trace. We sum over the traces
and add $80\Delta$ once for the common exceptional event. The probability
of misleading agreement on the
training sample is therefore at most
\[
       2\big(80\Delta+\Pi(2m)e^{-0.0006m}\big)
\]
since a fresh sample reveals enough disagreements with probability at
least $1/2$. Adding the two earlier failure probabilities keeps the
total below $0.1$ for large $C$. On success the excess loss of $g$ is at
most $0.04+0.05$.

The constants are uniform over finite restrictions, so
Lemma~\ref{l:extension} extends the learner to countably supported
populations. The reverse bound follows by applying the agnostic guarantee
to realizable populations.
\end{proof}

For $p=0$ empirical risk minimization with the same trace deviation
estimate gives $M_0\lesssim1+v$, matching the lower bound from unseen
labels.

\section{Growth of sets of distinct samples}\label{s:ordinary}

Our definition counts each sample once. The duality theorem allows
arbitrary weights, and its natural domain is a grid of tables with
blanks. The main point of this section is that neither freedom is
needed, even if we prescribe the length of the samples up to a constant
factor.

How many edits should we allow at a proposed sample size $m$? We want
the reciprocal of the expansion factor to be comparable to the privacy
slack, unless this would use up the whole sample. For integers $m\ge2$
and $1\le p\le\infty$ put
\[
    a=a_p(m)=\min\{m,\lceil p\log_2m\rceil\},\qquad r=a/m ,
\]
with $a_\infty(m)=m$. Thus $a$ edits per $m$ records must yield a
factor $2^a$, and $2^{-a}\asymp m^{-p}$ whenever $a<m$.

\begin{theorem}[Expansion at a prescribed sample length]\label{t:tables}
Fix $0<\alpha<1/2$. A witness is a finite nonempty set $S$ of
distinct full realizable tables of a common length satisfying
\begin{equation}\label{e:tables}
           |A^r|\ge 2^a |A|
        \quad\text{whenever }\varnothing\ne A\subseteq S
                                  \text{ and }c(A)\le\alpha .
\end{equation}
For $1\le p\le\infty$, if $m\le c_\alpha M_p$, such a set exists
at length $C_\alpha m$. For every $p_0>1$, uniformly over
$p_0\le p\le\infty$, if $m\ge C_{\alpha,p_0}M_p$, no such set
exists at any length, even with blanks.

Every witness has length at least $\alpha m$ and requires at least
$2^{\alpha m}$ distinct concepts to realize its tables. All assertions
hold with individual fit in place of mean conflict.
\end{theorem}

The size bounds follow from iteration. For the nonexistence assertion
we will integrate the probabilities from Theorem~\ref{t:ball}. The
existence assertion takes more work. Section~\ref{s:grid} constructs a
weighted witness, and Section~\ref{s:copies} encodes it by distinct
samples without introducing any new domain points.

\begin{proof}[Necessary size and upper bound on expansion]
If a fixed predictor fits a table exactly, it continues to fit to error
$\alpha$ through $\lfloor\alpha/r\rfloor$ steps. By
Lemma~\ref{l:iterate} the fraction of $S$ it fits exactly is therefore
at most $2^{-a(1+\lfloor\alpha/r\rfloor)}\le2^{-\alpha m}$. Covering $S$
by the exact fits of its realizers takes at least $2^{\alpha m}$
concepts. On the other hand, if the tables have length $l$, independent
fair bits on the coordinates fit each table with probability at least
$2^{-l}$. Averaging gives $l\ge\alpha m$.

Now suppose length $s$ is feasible with slack $\delta_0\le1/s$, and
let $R$ be as in Section~\ref{s:transfer}. For every probability
weighting $w$ of a finite list of observations and $0<b<1/2$, we claim
\begin{equation}\label{e:growthup}
      \min_{A\ b\text{-compatible},\,w(A)>0}
            w(A^r)/w(A)\le e^{C_b sr}\quad(r\le c_b R).
\end{equation}
Indeed, take $\xi=b$ in Theorem~\ref{t:ball} on the union of the
supports (adjoin one point if all tables are blank). Each nonempty
level set $A_{g,t}=\{P:Q_P(g)\ge t\}$ for $0<t\le1$ is $b$-compatible.
Its contribution to the total weight sums to
$\sum_g\int_0^1 w(A_{g,t})\,dt=1$. For the enlarged sets the identity
at the start of Section~\ref{s:transfer} and \eqref{e:ball} give
\[
   \sum_g\int_0^1 w(A_{g,t}^{\,r})\,dt
    =\sum_P w(P)\sum_g\max_{P':\dd(P,P')\le r} Q_{P'}(g)
    \le e^{C_bsr}.
\]
Since only finitely many level sets occur, some set of positive weight
has ratio at most $e^{C_bsr}$, proving \eqref{e:growthup}. With
$b=\alpha/2$, the resulting set is admissible for either test.

If $s=1$ or $\delta_0\le e^{-2s}$, the prior of Lemma~\ref{l:prior} fits
at least an $e^{-O_b(s)}$ fraction of the weight to error $b/2$ in
expectation. Starting the iteration at this error gives
\eqref{e:growthup} at every radius. Otherwise, with $s=M_p<\infty$ and
the prescribed slack at $s$, we have $s\ge2$, $p<\infty$ and
$R=(1+(p-1)\log s)/(40s)$. We must check that the radius $a/m$ has
entered the range of \eqref{e:growthup} by the time $m$ is a large
enough multiple of $s$. Writing $w=m/s\ge1$ and using $p\ge p_0>1$ gives
\[
     \frac rR\le\frac{40(p\log_2(sw)+1)}
                          {w(1+(p-1)\log s)}
                 \lesssim_{p_0}\frac{1+\log w}{w}.
\]
Hence for sufficiently large $w$ we can apply \eqref{e:growthup} and
bound log expansion by $C_bsr=C_ba/w<a\log2$, contradicting
\eqref{e:tables}.
\end{proof}

\subsection{Weighted expansion on a fixed grid}\label{s:grid}

Fix a grid. If every weighting admits a slowly expanding compatible
set, the dual prices of Theorem~\ref{t:packing} suggest a rule for
learning. At table $z$ draw a set with probability proportional to its
price, discounted exponentially in its distance from $z$, and return
a predictor fitting that set. We have to make this rule work with two
restrictions. The price bound holds only out to a specified distance.
Also, a predictor fitting the chosen set may have error close to $1/2$.
Improving it by reweighting the data will take us off the very grid
where we know the prices.

\begin{lemma}[Weighted expansion]\label{l:grid}
Fix $0<\alpha<b<1/2$ and $K_0\ge1$. There are constants $c>0$ and
$C\in\mathbb N$, $C\ge4$, such that the following holds for every $\cH$,
every integer $m\ge2$ and every $1\le p\le\infty$. Put $a=a_p(m)$,
$L=C^2m$ and take $j=Ca$ if $a<m$ and $j=L$ otherwise.
If $m\le c M_p$, some finite coordinate restriction admits a
probability vector $w$ on its length-$L$ grid such that
\[
              w(A^{j/L})\ge K_0 2^a w(A)
              \quad\text{for every $b$-compatible }A .
\]
Decreasing $c$ allows any prescribed constant lower bound on the
ratio of the number of coordinates to $L$.
\end{lemma}
\begin{proof}
Argue by contraposition. Put $K=K_0 2^a$ and suppose there is no such
vector on any finite restriction. On each grid the best expansion
is attained, since the inequalities $w(A^{j/L})\ge\kappa w(A)$ define
a closed subset of the simplex for each $\kappa$, even at $w(A)=0$.
The optimum is therefore strictly below $K$. By \eqref{e:dual} there
are nonnegative prices $\omega_U$ on the $b$-compatible sets with
the following property, writing $d$ for the number of edits.
\[
  \sum_{U:\,d(z,U)\le j}\omega_U
          < K\sum_{U:\,z\in U}\omega_U
          \qquad\text{at every table }z.
\]
In particular, every table belongs to a positively priced set. For each
such set we choose once and for all a predictor fitting it to error $b$.

Choose $b<b_1<b_2<1/2$. We will spend $b_1-b$ on the distance to
the chosen set and $b_2-b_1$ on rounding the reweighted sample. Take
a ratio $B'=b_+/b_->1$ of positive integers sufficiently close to $(1-b_2)/b_2$ that
\[
             \frac{1+(B'-1)b_2}{\sqrt{B'}}<1.
\]
As in Lemma~\ref{l:prior}, we multiply the weight of each record by $B'$
every time it is misclassified. Provided each prediction has error at
most $b_2$ under the resulting law at its round, the loss of the
majority after $T$ rounds is bounded by the $T$th power of this ratio.
We fix $T$ large enough to make this power less than $\rho_0/2$.

At any fixed prediction history the correct reweighting is easy to
implement by repetition. The issue is that the length of the resulting
list depends on the mistakes. Take an integer $H_0$ with
$b_+^T/H_0<b_2-b_1$, require $C$ to be divisible by $H_0$ and start
with $N=L/H_0$ slots, including blanks. A slot with $i$ mistakes so
far contributes $b_+^i b_-^{T-i}$ copies to a cycle ($i=0$ for a blank).
The length of the cycle lies between $N$ and $Nb_+^T$. Sampling uniformly
from it gives exactly the desired law.

Fix an order of the labeled records and the blank symbol. Sort each cycle
in this order and repeat it, stopping at $L$ entries.

\begin{claim}
At a fixed prediction history, the empirical law of the rounded table is
within $b_2-b_1$ of the exact reweighting in total variation. One input
edit requires at most
\[
 D_0=(H_0+1)b_+^T
\]
edits of the rounded table, independently of the history and the grid size.
\end{claim}
\noindent\emph{Proof of the claim.}
Only the last, possibly incomplete cycle affects the proportions, so the
total variation error is at most $Nb_+^T/L<b_2-b_1$. An edit can change the
cycle length. Delete from both rounded tables all copies of the changed
slot, distinguishing ties if necessary. Each table uses at most $H_0+1$
cycles, so at most $D_0$ entries disappear on either side. Both
remainders are prefixes of the same periodic sequence of common entries.
The tables thus share at least $L-D_0$ entries.

We can now make the choice of a set precise. An edit can move the
rounded table by $D_0$ positions, so the rule must put very little mass
within $D_0$ of any cutoff. Choose $\eta>0$ with
$3\eta D_0T<\log2$ and put
\[
          t=\lfloor(b_1-b)j\rfloor,\qquad
          \Delta=K e^{-\eta(t-D_0)} .
\]
We return the prediction associated with a set $U$ drawn with weight
\[
       \omega_U e^{-\eta d(z,U)}
                 \ind_{\{d(z,U)\le t\}} .
\]
When $j=L$ we omit the indicator, since the price inequality already
covers every set. In either case the normalizing constant is at least
$\sum_{U\ni z}\omega_U$.

For $j<L$, a set present on just one side of an adjacent comparison must
have distance greater than $t-D_0$ on that side and at most $j$. The
price inequality thus bounds the total probability of these sets by
$\Delta$. For $j=L$ every set is present on both sides, and the same
estimate bounds the probability of choosing a set farther than $t$ edits
away. Whenever the chosen set is within $t$, its predictor has loss at
most $b+t/L\le b_1$ on the rounded table and hence at most $b_2$ under
the exact reweighting.

For the privacy calculation, the terms present on both sides account
for at least $1-\Delta$ of each
normalizing constant, and each changes by a factor of at most $e^{\eta
D_0}$. Allowing the same factor for normalization gives a one-round
multiplier of at most $e^{2\eta D_0}/(1-\Delta)\le e^{3\eta D_0}$ for
large $C$. The slack is at most $\Delta$ if $j<L$ and zero if $j=L$.
Composing at fixed histories as in Section~\ref{s:transfer} keeps the
joint multiplier below two. In the truncated case the slack is at most
$2T\Delta$, which we must compare with the prescribed slack at the
\emph{final} length $16N$. Here $a=\lceil p\log_2m\rceil$, so
\[
 p\log(16N)\lesssim(1+\log C)a,\qquad
 t\ge (b_1-b)Ca-1,\qquad \log K=\log K_0+a\log2.
\]
Increasing $C$ buys linear growth in the exponent $\eta t$ at the cost
of logarithmic growth in $p\log(16N)/a$. A single choice of $C$ therefore
gives $2T\Delta\le(16N)^{-p}$ whenever $j<L$. At $j=L$ privacy is pure,
even for $p=\infty$.

In both cases we also require $N\ge512$ and $2T\Delta\le\rho_0$. With
probability at least $1-T\Delta$ all rounds achieve error at most $b_2$,
so the majority has mean loss at most $\rho_0/2+T\Delta\le\rho_0$.
Lemma~\ref{l:extension} now gives a learner at length
$16N=16C^2m/H_0$, contradicting $m\le cM_p$ once $c<H_0/(16C^2)$.

Finally, on any finite domain of size $n$, tilting the uniform prior on
all labelings as in Lemma~\ref{l:prior} gives $M_p\le M_\infty\le A(1+n)$
for an absolute $A$. Thus $m\le cM_p$ implies $n/L\ge1/(2AcC^2)$, so
decreasing $c$ gives any prescribed ratio. Enlarge the witnessing
restriction to the whole domain when finite, or to any desired finite
size otherwise, and extend $w$ by zero. If $A$ is compatible on the
larger grid and $A_0$ is its intersection with the old grid, then
$w(A)=w(A_0)$. When $A_0\ne\varnothing$ it is compatible there, and
its old $j$-edit neighborhood lies inside the new neighborhood of $A$.
Hence $w(A^{j/L})\ge w(A_0^{j/L})\ge K w(A)$, with the zero-weight
case immediate.
\end{proof}

\subsection{Encoding multiplicities on the original domain}\label{s:copies}

Why not clear denominators in Lemma~\ref{l:grid} and make the resulting
number of copies of each table? Even for rational weights this number
can greatly exceed the number of tables within a few edits of the
original. We need a bound in terms of the size of a \emph{ball}, even
when the grid itself is much larger. The following rounding argument
gets such a bound by discarding part of the space.

Suppose each $t$-ball in a finite metric space contains at most
$\Delta\in\mathbb N$ points, and positive weights give expansion at
least $K\ge1$ at radius $t$ on the nonempty members of a hereditary
family. We claim that some nonempty subspace admits positive integer
weights at most $(16\Delta)^{16}$ with expansion at least $K/8$ at
radius $2t$ for the same family.

Normalize the weights to sum to one. We will retain points from one
interval of comparable weights. A point $x$ is light if some point
within distance $t$ weighs more than $16\Delta$ times as much. Charge
each light point to one such neighbor. A neighbor receives at most
$\Delta$ charges, totaling at most $1/16$ of its own weight, so the
light points together weigh at most $1/16$.

We partition the values $\log_{16\Delta} w_x$ into intervals of length
$16$ with a uniform random shift. In expectation only $1/8$ of the mass
falls within one unit of a boundary. Together with the bound on light
points, this gives a shift and an interval $U$ of positive mass in which
at least three quarters of the mass is neither light nor within one unit
of a boundary. For each such good point $x$, a neighbor outside $U$ must
weigh less than $w_x/(16\Delta)$, since the other possibility would make
$x$ light. Summing over all neighbors of each $x$ in an allowed set $A$
of good points leaves
\[
                w(A^t\cap U)\ge (K-1/16)w(A).
\]

Some of the mass in $A^t\cap U$ may lie on bad points. Let $R$ initially
consist of the good points of $U$. As long as an allowed nonempty
$A\subseteq R$ satisfies
\[
             w(A^{2t}\cap R)<(K/4)w(A),
\]
remove $A^{2t}\cap R$ from $R$. The reason for doubling the radius
is that the successive starting sets $A_i$ are now more than $2t$
apart. Their original $t$-neighborhoods in $U$ are disjoint, even
when we count the bad points. Hence the total mass removed is at most
\[
      \frac K4\sum_i w(A_i)
         \le \frac{K}{4(K-1/16)}w(U)<\frac34 w(U).
\]
Since the good points initially carry at least $3w(U)/4$, a nonempty $R$
survives with expansion at least $K/4$ at radius $2t$.
Dividing by the smallest surviving weight puts all weights in
$[1,(16\Delta)^{16}]$, where rounding up costs at most a further factor
of two.

\begin{proof}[Existence of witnesses in Theorem~\ref{t:tables}]
We shall reserve a fraction $128/(H+128)$ of each sample for
distinguishing copies and for padding. To keep the loss on the remaining
fraction small, we fix $\alpha<b<1/2$ and take an integer $H\ge2$ large
enough that $\alpha'=(1+128/H)\alpha<b$. We apply Lemma~\ref{l:grid}
with $K_0\ge32/(1-\alpha'/b)$, decreasing $c$ there so that the
restriction has $n\ge128^2 L$ coordinates. Write $K=K_0 2^a$ and
discard points of weight zero.

We first need a common labeled point to fill the blanks. Choose a
realizer per table and fix one coordinate. Keeping the tables whose
realizers give the more frequent label there by weight leaves at
least half the mass. This restriction may have spoiled expansion, so
we repeat the deletion argument above.
Set $j'=\min(L,2j)$. Among the remaining tables, whenever a nonempty
$b$-compatible set expands by less than $K/4$ in $j'$ edits, delete its
entire $j'$-neighborhood there. For $2j<L$ the original $j$-neighborhoods
of the triggering sets are disjoint. For $2j\ge L$ there can be at most
one deletion. In either case each original neighborhood has at least $K$
times the starting weight of its set, so the deletions cost at most one
quarter of the original mass in total.

We now fill the blanks with the common labeled point, adding the weights
of tables that become identical. Since a blank incurs no loss, any
predictor fitting a filled table also fits all its preimages. The
preimage of a compatible set thus expands by at least $K/4$, and filling
contracts edit distance, so its neighborhood maps into the neighborhood
of the filled set. This proves the same expansion bound for full tables.

How many copies can we distinguish near one full table? A member of
a $j'$-edit ball is specified by $j'$ positions containing all changes
and the new multiset on those positions. Since $j'\le L\le n$, the
ball has size at most
\[
     \Delta=\binom L{j'}\binom{2n+j'}{j'}
              \le \left(\frac{eL}{j'}\frac{3en}{j'}\right)^{j'}
              \le (30(n/j')^2)^{j'} .
\]
Applying the rounding argument on a subspace gives multiplicities at
most $(16\Delta)^{16}$ and expansion at least $K/32$ in $2j'$ edits.
To see that the domain has room for these copies, put $x=n/j'$.
Since $x\ge n/L\ge128^2$, we have
$16\Delta\le(480x^2)^{j'}\le x^{3j'}$ and
\[
 \binom{n}{128j'}\ge(x/128)^{128j'}\ge x^{64j'}\ge(16\Delta)^{16}.
\]
Hence, for any given base $P$, we can index its copies by distinct sets
$I$ of $128j'$ coordinates. We may reuse these sets for other bases.

For each $P$ we choose a realizer with the common label and use it to
label all coordinates in $I$. This gives the three parts of
Table~\ref{tab:encoded}, which agree with a single realizer and have
total length $(H+128)L$.
\begin{table}[htbp]
\centering
\begin{tabular}{lrc}
 \toprule
 Records & Number of slots & Dependence\\
 \midrule
 $H$ repetitions of the base & $HL$ & $P$\\
 One labeled record per member of $I$ & $128j'$ & $P,I$\\
 Copies of the common labeled point & $128(L-j')$ & None\\
 \bottomrule
\end{tabular}
\caption{Encoding the copy of $P$ indexed by $I$. All copies
share the same padding.}\label{tab:encoded}
\end{table}

A coordinate in $I$ may already occur in $P$. Even then, after
subtracting the fixed padding, division of each labeled count by $H$
recovers the base count as the quotient. The remainder is one exactly at
the labeled coordinates encoding $I$, so distinct copies give distinct
full tables.

We also need \emph{every} copy of a nearby base to be within reach. If
two bases differ by at most $2j'$ edits, any two of their copies differ
in at most $2Hj'$ entries of the repeated part and $128j'$ entries of
the code. For $a<m$ the distance is therefore at most
\[
 \frac{2Hj'+128j'}{(H+128)L}\le \frac{4a}{Cm}\le \frac{a}{m},
\]
since $j'\le2Ca$, $L=C^2m$ and $C\ge4$. When $a=m$ the radius is already one.

Finally take any nonempty set $A$ of encoded tables with $c(A)\le\alpha$.
The repeated base occupies a fraction $H/(H+128)$ of each table, so
the pooled majority has mean loss at most $\alpha'$ on the bases
counted once per member of $A$. At least a fraction $1-\alpha'/b$ of $A$
therefore projects to bases fitted individually to $b$. Their total
multiplicity is at least $(1-\alpha'/b)|A|$, even if $A$ contains only
some copies of each base. As all copies of their neighbors within $2j'$
edits belong to $A^r$, we obtain
\[
       \frac{|A^r|}{|A|}\ge \frac{K_0 2^a}{32}(1-\alpha'/b)\ge2^a .
\]
This proves \eqref{e:tables} for mean conflict and hence also for
individual fit.
\end{proof}

\subsection{Sample complexity from growth}\label{s:rate}

\begin{theorem}[Growth formula]\label{t:rate}
For $0<\alpha<1/2$ and any fixed $p_0>1$, uniformly for
$p_0\le p\le\infty$,
\begin{equation}\label{e:rate}
 M_p\asymp_{\alpha,p_0}
 1+\sup_{0<r\le1}\frac{\min\{\log\G_\alpha(r),p\log(e p/r)\}}r .
\end{equation}
At $p=\infty$ the cap is omitted, and the result is also comparable
to $1+\log\G_\alpha(1)$. These formulas hold for full tables alone
and for tables with blanks, with either mean conflict or individual fit.
\end{theorem}
\begin{proof}
Write $s=M_p$. On the witnesses of Theorem~\ref{t:tables} the cap
hardly changes the lower bound. Indeed, for each integer $2\le m\le
c_\alpha s$ the theorem gives full tables with log expansion at least
$a\log2$ at radius $r=a/m$. For finite $p$ we have
$a\le p\log_2m+1$, whence $pm/a\gtrsim m/\log m$ and
$\log(e p m/a)\gtrsim\log m$. Thus the cap too is at least a constant
times $a$. Dividing by $r$ gives a value $\gtrsim m$ in
\eqref{e:rate}. We may take the largest such $m$ or arbitrarily large
$m$ if $s=\infty$, with the additive one covering bounded $s$. For pure
privacy we have used only $r=1$.

For the reverse inequality, assume $s<\infty$ and consider how far
\eqref{e:growthup} goes towards bounding the numerator by $O(sr)$. In
the common prior case it covers every radius. Otherwise $s\ge2$ and the
estimate applies up to radius $c_\alpha R$, where $R=(1+(p-1)\log
s)/(40s)$. Beyond this point we can bound the numerator using the cap
alone. The restriction $p/(p-1)\le p_0/(p_0-1)$ gives
$p/r\lesssim_{\alpha,p_0}s/\log s$ throughout this remaining range, so
\[
   p\log(e p/r)\lesssim_{\alpha,p_0}p\log s
                     \lesssim_{\alpha,p_0}sr .
\]
The comparison of $p$ with $p-1$ explains the dependence on $p_0$.
\end{proof}

For fixed $1<p<\infty$, all the caps in \eqref{e:rate} are comparable
to $\log(e/r)$, with constants depending on $p$. A witness for $k$
reaches this cap up to constants at $r=1/k$. Conversely, the length
control in Theorem~\ref{t:tables} lets us choose the radius where this
happens. Write $d=M_2$.

\begin{proof}[Proof of Theorem~\ref{t:main}]
With $\alpha=1/64$, a witness for $k\ge2$ as in Section~\ref{s:flagship}
makes both terms in the minimum in \eqref{e:rate} at least $\log k$ at
$p=2$, $r=1/k$. Thus $k\log(e k)\lesssim d$.

For the converse we choose $m=\lceil C k\log(e k)\rceil$ so that
$a_2(m)/m\le1/k$ and $2^{a_2(m)}\ge k$, which holds for a sufficiently
large absolute $C$. Whenever $k\log(e k)\le c d$ for small enough $c$,
the full samples given by Theorem~\ref{t:tables} then witness $k$ at a
common length $O(k\log(e k))$. In particular $d=\infty$ exactly when the
successful integers are unbounded.

When $d$ is finite the supremum $k_*$ is attained, so we can apply the
two implications to success at $k_*$ and failure at $k_*+1$ to obtain
\[
       k_*\log(1+k_*)\lesssim d
          \lesssim (k_*+1)\log(e(k_*+1))
          \lesssim k_*\log(1+k_*).
\]
At $k_*=1$ the first inequality uses only $d\ge1$.
Theorem~\ref{t:rate} compares $M_p$ to $d$ for fixed $1<p<\infty$,
and Proposition~\ref{p:agnostic} compares $\MP_p$ to $M_p$.
\end{proof}

Exactly the same proof works for any fixed tolerance in $(0,1/2)$,
with constants depending on the tolerance. At $1/2$ the definition
would lose all information, since the entire pool always has
conflict at most $1/2$.

This also proves \eqref{e:intro}. The fixed-marginal estimate
\eqref{e:VC} and the classical VC theorem give its first line on
full tables. Applying \eqref{e:rate} to these tables and using
$2\log(2e/r)\asymp\log(e/r)$ gives the other two lines.

\paragraph{Finite computation.}
For a concept matrix with $n$ columns the uniform prior on all labelings
gives $M_2\le M_\infty\lesssim1+n$. We can therefore restrict the search
to $2\le m\le C(1+n)$. For each $m$ we test \eqref{e:tables} at $p=2$,
$\alpha=1/64$ on the finite grid of full samples of length $C_\alpha m$,
using only integer comparisons. By Theorem~\ref{t:tables} the largest
successful $m$, or one if none succeeds, is within constant factors of
$M_2$. The search is finite, although the number of candidate sets can
be very large.

\subsection{The boundary of the parameter range}\label{s:scope}

When the slack is $1/n$, the radius available in
Section~\ref{s:transfer} shrinks to order $1/n$. We can quantify the
resulting loss by comparing two different caps beyond this radius,
obtaining
\begin{equation}\label{e:critical}
  \VP_{\cH}(1)\lesssim M_1\le M_2\lesssim M_1\log(eM_1).
\end{equation}
Recall that $g(r)$ in \eqref{e:intro} counts full samples at tolerance
$1/64$. For $s=M_1<\infty$, \eqref{e:growthup} gives $g(r)\lesssim sr$
up to $c/s$. Beyond $c/s$, dividing a constant by $r$ costs $O(s)$,
whereas dividing $\log(e/r)$ by $r$ costs $O(s\log(es))$. This proves
the outer inequalities by the definition of $\VP_{\cH}(1)$ and
\eqref{e:intro}. The middle inequality compares the two privacy
requirements at the same length.

\paragraph{Other fixed values of $\varepsilon$.}
Changing $\varepsilon$ to any other fixed positive value affects
Theorem~\ref{t:main} only through its constants. To see why the exponent
matters in this comparison, suppose first that $0<\varepsilon<1$ and
take an integer $K$ with $1+(e-1)/K\le e^\varepsilon$. Subsampling $n$
out of $Kn$ records divides the slack by $K$, whereas the required slack
decreases by $K^p$. We compensate by starting at exponent $p+1$. If
$M_p<\infty$, Theorem~\ref{t:main} gives $M_{p+1}\asymp_p M_p$, and
Lemma~\ref{l:slack} (with the construction in
Proposition~\ref{p:agnostic} for agnostic learning) supplies a
learner at exponent $p+1$ and length $n=O_{p,\varepsilon}(M_p)$ with
$n\ge K^{p-1}$. The subsampling argument of Lemma~\ref{l:extension} now
gives slack $n^{-(p+1)}/K\le(Kn)^{-p}$. The reverse
bound follows by relaxing privacy.

When $\varepsilon>1$ relaxing privacy gives the upper bound. For the
lower bound, given a learner on $s$ examples we subsample $s$ out of
$Ks$ for an integer $K\ge(e^\varepsilon-1)/(e-1)$ so that the new
multiplier is at most $e$. If $s\ge K$, taking $p'=(1+p)/2$ gives
$s^{-p}/K\le(Ks)^{-p'}$, so $M_p\asymp_p M_{p'}\lesssim_p Ks$. For $s<K$
we can still use $s^{-p}/K\le1/(Ks)$ to conclude that $M_1\le Ks$. The
logarithm in \eqref{e:critical} is then bounded in terms of
$\varepsilon$ for the least such $K$, giving $M_2\lesssim
M_1\log(eM_1)=O_\varepsilon(s)$ and hence $M_p\asymp_p
M_2=O_{p,\varepsilon}(s)$. Both lower bounds apply to agnostic learners
since these also learn realizable distributions.

\section{Products on disjoint domains}\label{s:products}

Suppose two factors are learned on disjoint blocks, one with ten times
as many records as the other. Running each learner at its own privacy
parameters gives the smaller block a much larger additive error. Yet a
replacement in that block is a replacement in the full table, and the
slack is prescribed at the full length. The same difficulty arises
even for identical factors, since the sample itself determines how
many records land in each block.

We compare the factors at a common height $t$ in \eqref{e:V}. Its
operational meaning is that on a table of length $m$ the slack for
one edit will be of order $e^{-t}/m$. For finite $t\ge1$ write
$v=\VP_{\cH}(t)$. Changing the height by a constant factor costs at most
that factor, since
\begin{equation}\label{e:reg}
       \VP_{\cH}(t)\le\VP_{\cH}(\lambda t)
                      \le\lambda\VP_{\cH}(t)\qquad(\lambda\ge1).
\end{equation}
We will need a learner only when $\log v=O(t)$. In this range one can
choose the exponent in Theorem~\ref{t:rate} to match the prescribed
slack.

\subsection{The cost of a fixed height}\label{s:height}

\begin{lemma}[Learning at a fixed height]\label{l:height}
Fix $A,B\ge1$ and $0<\xi<1/2$.
If $v\le e^{Bt}$ and $m\ge C_{A,B,\xi} v$, every finite restriction
has output laws on its realizable length-$m$ tables, including
blanks, of mean loss at most $\xi$ with
\[
           D_{5/4}(Q_x,Q_y)\le e^{-At}/(16m)
           \qquad\text{for each ordered one-edit pair }x,y.
\]
Conversely, suppose that at a common $m\ge512$ all finite
restrictions have such laws with mean loss at most
$\eta_*=10^{-6}$, multiplier at most $256$ and slack at most
$e^{-t}/m$. Then $v\lesssim m$.
\end{lemma}

\begin{proof}
If $t\ge v$, then $\min(t,g(r))\le(v-1)r<t$, so the cap in \eqref{e:V}
never binds. In this case \eqref{e:intro} gives $M_\infty\lesssim v$,
and Lemma~\ref{l:slack} supplies the laws. For $t<v$, the slack we
need suggests an exponent of order $t/\log(ev)$ at length comparable
to $v$. Adding two keeps it uniformly above one. Take
\[
                      p=2+\frac{At}{\log(ev)} .
\]
At $r<1/v$ the definition of $v$ already gives $g(r)\le vr$. At
$r\ge1/v$ we have $p\log(ep/r)\le p\log(epv)\lesssim_{A,B} t$ because
$t<v\le e^{Bt}$. Thus Theorem~\ref{t:rate} on full samples gives
$M_p\lesssim_{A,B}v$, and for $m$ sufficiently large relative to $v$,
\eqref{e:change} gives slack $(32m)^{-p}\le e^{-At}/(16m)$.

Conversely, using Lemma~\ref{l:extension} at $n=1024m$ brings the
multiplier below $e$ and gives slack $\delta_0=e^{-t}/n$. The accuracy
condition holds because $3\cdot256\eta_*+1/512<1/128$. For $t\ge 2n$,
the common prior lemma gives $v\le\VP_{\cH}(\infty)\lesssim n$.
Otherwise \eqref{e:growthup} bounds $g(r)$ by $O(nr)$ up to radius
$c(1+t)/n$, beyond which $t\lesssim nr$. This bounds the capped growth
at every radius.
\end{proof}

\subsection{Independent blocks and a choice of one block}

With all blocks active we shall add their costs. If only one block can
be active, we can take the maximum, with no dependence on how many
blocks there are to choose from.

\begin{proposition}[Independent products and alternatives]\label{p:blocks}
Let $I$ index a finite nonempty family of nonsingleton classes $\cH_i$ on
disjoint domains. For finite $B,t\ge1$ write $v_i=\VP_i(t)$. For the
independent product $\mathcal A_I$ the costs add whenever their sum is at
most $e^{Bt}$,
\begin{equation}\label{e:product}
    \VP_{\mathcal A_I}(t)\asymp_B W,\qquad
          W=\sum_{i\in I}v_i\le e^{Bt}.
\end{equation}
Let $\mathcal B$ consist of the zero concept and the concepts that agree
with a member of $\cH_i$ on a single block $i$ and are zero elsewhere.
Here it suffices that $v=\max_{i\in I}v_i\le e^{Bt}$, in which case
\begin{equation}\label{e:one}
                        \VP_{\mathcal B}(t)\asymp_B v.
\end{equation}
\end{proposition}

\begin{proof}
For the lower bound in \eqref{e:product} we draw a hard table in
each block independently. This requires some care about the order of
the choices. Once the tables in all other blocks are fixed, a joint
rule induces a rule in block $i$. We need a single distribution there
that is hard for every induced rule.

Let $n_i=\max(1,\lfloor c v_i\rfloor)$ for a small absolute $c$. When
$n_i\ge512$, the converse of Lemma~\ref{l:height} gives a finite
restriction on which no family of laws at length $n_i$ with multiplier
$5/4$ and slack $e^{-2t}/n_i$ has mean loss at most $\eta_*$ everywhere.
Since the families satisfying these comparisons form a nonempty compact
convex polytope, finite minimax gives a single distribution on
realizable tables forcing expected loss at least $\eta_*$ against every
such family.

When $n_i<512$, it suffices to give a fair label to a point where two
concepts disagree and leave the other slots blank. The output on the
all-blank table guesses the label with probability $1/2$, so applying
the one-edit comparison and averaging over the label bounds the success
probability by $(5/4)/2+e^{-2}$. Even after division by $n_i$ the
resulting error exceeds $\eta_*$.

We draw these tables independently and concatenate them, obtaining
length $N=\sum_i n_i\asymp W$. If $\VP_{\mathcal A_I}(t)$ were less than
a sufficiently small multiple of $W$, Lemma~\ref{l:height} with $A=2$
would give laws at length $N$ with mean loss at most $\eta_*/2$. Now
condition on every block except $i$. Its input still has the
distribution just chosen, and restricting the prediction to block $i$
gives a family satisfying the required comparisons since $N\ge n_i$. Its
expected loss is thus at least $\eta_*$. Averaging these bounds with
weights $n_i/N$ contradicts the joint guarantee.

For the reverse inequality reserve $m_i=\lceil K v_i\rceil$ slots
for block $i$, and take $m=\sum_i m_i$. Even the smallest block must
meet a bound of order $e^{-t}/m$. Here we use the hypothesis
$W\le e^{Bt}$. Apply Lemma~\ref{l:height} on each finite restriction
at length $m_i$ with $A=B+3$, $\xi=\eta_*/4$ and $K$ sufficiently
large. Then
\[
       \Delta_i\le e^{-(B+3)t}/(16m_i)\le e^{-t}/(8m),
       \qquad m/m_i\le 2W .
\]
If $l_i$ records actually fall in block $i$, we choose $\min(l_i,m_i)$
of their positions uniformly and fill any unused slots with blanks. We
then apply the laws independently and concatenate the predictions. If
the restriction misses a block, we can include an arbitrary point there
and restrict the prediction afterwards.

Couple the subsamples before and after a deletion by using the same
random ordering and keeping up to the first $m_i$ available records.
If a sampled record is deleted, at most one other record takes its
place. The padded tables thus differ by at most one edit. Reversing the
coupling handles insertion, so even a replacement across blocks takes
only two comparisons through a realizable intermediate table.
This gives multiplier at most $(5/4)^2$ and slack at most
$(1+5/4)\max_i\Delta_i$.

The selected positions account for at most $\xi m_i$ mistakes in
expectation. When $l_i>m_i$, exchange a uniform omitted position with
a uniform selected position. The new subset is uniform and the formerly
omitted position is uniform within it. Its expected error after the
exchange is thus at most $\xi$, and the one-edit comparison bounds
its expected error before the exchange by $(5/4)\xi+\Delta_i$. Summing
over blocks, the expected number of mistakes is at most
$\xi m+((5/4)\xi+\max_i\Delta_i)m\le\eta_*m$ for large $K$. The
converse of Lemma~\ref{l:height} proves \eqref{e:product}.

\paragraph{One active block.}
For \eqref{e:one} the lower bound follows by restriction to a block
attaining the maximum.

For the upper bound it may seem that we have to identify the active
block. When $t\ge v$, every factor has pure cost $O(v)$ and we can
avoid identification altogether. On a finite restriction, independently
in each block, draw from the common prior of
Lemma~\ref{l:prior} with small fixed probability $\gamma$ and otherwise
predict zero. On the active block the probability of error at most
$\gamma$ is at least $\gamma e^{-O_\gamma(v)}$. Off that block the
expected loss is at most $\gamma$, so independently with probability at
least $1/2$ the loss there is at most $2\gamma$. For the zero target
only the latter estimate is needed. Taking $3\gamma<1/128$ and iterating
as in \eqref{e:growthup} gives $g_{\mathcal B}(r)\lesssim vr$.

For $t<v$ we can use the locations of the positive records. With
$m=\lceil Kv\rceil$ slots and $n_i$ positives in block $i$, draw a
block or the zero prediction with weights
\[
            w_i=\exp(a n_i)-1,\qquad w_0=64m e^t ,
\]
where $a=1/4$ and outcome zero predicts zero everywhere. By
realizability at most one block has positive weight. If selected, it
receives its records padded to $m$ slots and uses Lemma~\ref{l:height}
with $A=1$, $\xi=\eta_*/4$, while we predict zero outside it. When the
positive fraction exceeds $\eta_*/4$, the probability $w_0/(w_0+\sum_i
w_i)$ of choosing zero is at most $\eta_*/4$ for large enough $K$, since
$t<v\le m/K$. Otherwise the zero prediction itself costs at most
$\eta_*/4$. Either way the mean loss is at most $\eta_*/2$.

The subtraction of one in $w_i$ ensures that blocks with no positives
receive no weight. Deleting a positive changes just one weight, from
$e^a w'_i+e^a-1$ to $w'_i$, whereas deleting a negative leaves the
weights unchanged. The selection laws thus compare with multiplier two
and slack $(e^a-1)/w_0$, using the bound $e^a+(e^a-1)/w_0$ on the ratio
of normalizing sums for the reverse direction. Conditional on a common
outcome, the laws compare with multiplier $5/4$ and slack
$e^{-t}/(16m)$. By discarding the excess selection mass before comparing
the conditional laws on the remainder, we add the slacks and multiply
the multipliers. Two such comparisons handle a replacement with
multiplier below seven and slack below $e^{-t}/m$, as required for
\eqref{e:one} by Lemma~\ref{l:height}.
\end{proof}

\subsection{Random covers and constrained products}

Suppose a permitted set has $l\ge1$ blocks. Without knowing which
blocks they are, color all blocks independently with $l$ colors.
With probability $l!/l^l\ge e^{-l}$ the active blocks get distinct
colors. On this event we have an independent product over colors with
at most one active block per color, just the two cases of
Proposition~\ref{p:blocks}. For unequal costs we will color separately
within each cost range.

The next lemma accounts for the price of a successful guess. A success
probability of $e^{-L}$ costs only $O(L)$ in addition to the cost of
the chosen class. We allow two predictions to be combined because in
Section~\ref{sec:vcone} we will guess an ordering of a tree and use
two thresholds to specify an interval.

\begin{lemma}[Random covers]\label{l:randomcover}
Fix $B,t\ge1$, $1\le v\le e^{Bt}$ and $L\ge0$. On each finite
restriction suppose we can draw, independently of the sample, a
class of the form
\[
 \{x\mapsto f_x(h_1(\phi_1(x)),h_2(\phi_2(x))):
             h_j\in\mathcal A_j\},\qquad \VP_{\mathcal A_j}(t)\le v .
\]
The maps $\phi_j$, the Boolean functions $f_x$ and the component
classes may all depend on the draw. A draw succeeds on a sample if its
class contains a predictor of error at most $\tau$ on that sample.
For each nonempty realizable sample, suppose this event is measurable
and has probability at least $e^{-L}$.
For sufficiently small absolute $\tau>0$, this implies
$\VP_{\cH}(t)\lesssim_B v+L$.
\end{lemma}
\begin{proof}
Fix a finite restriction and put $m=\lceil K(v+L)\rceil$. Group two
draws together if they succeed on exactly the same nonempty realizable
samples of length at most $m$. There are only finitely many such
samples, so the groups are measurable. From each group $z$ of positive
probability $\pi_z$ retain one draw, with its maps, Boolean functions
and component classes, and give it weight $\pi_z$. This preserves the
success probability for every such sample. We apply the cover
to the nonblank records of an $m$-slot table. If all slots are blank,
every draw succeeds.

We choose a group and two traces in a single draw. For each $z$
list all pairs of traces on the nonblank positions, one trace from
each component. Give a pair weight $\pi_z e^{-E}$ if its Boolean
combination makes $E$ mistakes. Two pairs giving the same prediction
are kept separate, since after a replacement it is the extensions of
the individual traces that we can count. The cube in
the proof of \eqref{e:VC} uses full samples, so each component has VC
dimension $O(\VP(1))=O(v)$, and precomposition can only decrease it.
Given $\eta>0$, Sauer--Shelah therefore bounds the number of pairs per
group by $e^{\eta m}$ for large $K$.

The covering hypothesis gives a lower bound $e^{-L-\tau m}$ on
the sum of the weights. Under a proportional draw the penalty $e^{-E}$
cancels in the exponential moment, so
$\E e^E\le e^{\eta m+L+\tau m}$ and $\E E\le\eta m+L+\tau m$.
Map the nonblank records by each $\phi_j$ and relabel them by the
corresponding trace. Both tables are realizable. Apply
Lemma~\ref{l:height} independently with $A=1$ and $\xi=\eta$, then
combine the predictions by the Boolean rule. Each additional mistake
requires a mistake by at least one component. The resulting mean loss
is at most $3\eta+1/K+\tau\le\eta_*$ for small $\eta,\tau$ and large $K$.

For privacy, group the pairs by $z$ and their restrictions to the
common positions, just as in Proposition~\ref{p:agnostic}. Each common
pair has between one and four extensions on
either table, counting a blank as one possibility. If it makes $j$
mistakes on the common positions, the combined weight of its extensions
lies between $\pi_z e^{-j-1}$ and $4\pi_z e^{-j}$. The group
probabilities after normalization thus compare within $(4e)^2$. For any
two extensions on opposite sides, each component sees at most one edit.
Removing the mass in excess of the factor $5/4$ in each component and
multiplying the remaining subprobabilities gives multiplier $(5/4)^2$
with slack at most $2e^{-t}/(16m)$. Since this holds for every pair of
extensions, we may average over the two conditional choices. Comparing
the group probabilities last leaves the slack unchanged and gives
multiplier $25e^2<256$. Lemma~\ref{l:height} now gives the desired
bound.
\end{proof}

\begin{proposition}[Constrained products at a fixed height]\label{p:constrained}
For $\mathcal A$ and $\mathcal I$ as in Theorem~\ref{t:assemble} and
finite $B,t\ge1$,
\begin{equation}\label{e:constrained}
    \VP_{\mathcal A}(t)\asymp_B W(t),\qquad
    W(t)=\max_{I\in\mathcal I}\sum_{i\in I}\VP_i(t),
    \quad\text{provided }W(t)\le e^{Bt}.
\end{equation}
\end{proposition}
\begin{proof}
For each nonempty $I\in\mathcal I$, the restriction to the blocks in $I$
contains their independent product. Proposition~\ref{p:blocks} gives the
lower bound by maximizing over $I$.

For the upper bound, first guess how many bins we need at each cost.
Assign block $i$ the integer $a=\lceil\VP_i(t)\rceil$, and let $n_a$
count active blocks of that type in a permitted set. Since
$\sum_a a n_a\le2W(t)$, the sorted list of active integers has a
unary encoding of length $O(W(t))$. Thus even a uniform guess among
all possible vectors $(n_a)$ succeeds with probability at least
$e^{-O(W(t))}$, regardless of the number of inactive blocks.

For each $a$ with $n_a>0$, we assign all blocks of that type
independently and uniformly to $n_a$ bins. We allow at most one active
block in each bin, take the independent product over bins and predict
zero on unassigned blocks. Given the correct count vector for a fixed
target, the probability that its active blocks land in distinct bins is
\[
         \prod_{a:n_a>0}\frac{n_a!}{n_a^{n_a}}
                  \ \ge\ e^{-\sum_a n_a}.
\]
On this event the product contains the target. Including the probability
of the initial guess, the covering probability is at least
$e^{-O(W(t))}$.

By \eqref{e:one}, a nonempty bin of type $a$ has value $O_B(a)$, so the
sum over bins is $O_B(W(t))$. This is still at most $e^{B't}$ for a
constant $B'$ depending only on $B$, allowing us to apply
\eqref{e:product}. Empty bins and unassigned coordinates require only
fixed predictions. We can impose these in the Boolean rule of
Lemma~\ref{l:randomcover} and take the second component constant. The
lemma now proves the upper bound, including the case in which we guess
the empty set.
\end{proof}

\subsection{Choosing the height from the factors}

\begin{proof}[Proof of Theorem~\ref{t:assemble}]
Only the logarithm of the product cost enters the choice of height.
It will therefore suffice to locate the cost within polynomial factors.
Write $a_i=k_*(\cH_i)$. A witness for $a_i\ge2$ at radius $1/a_i$
gives $a_i\lesssim\VP_i(1)$, which also holds at one. On the other hand,
\eqref{e:intro} and Theorem~\ref{t:main} give $\VP_i(1)\lesssim
M_2(\cH_i)\asymp a_i\log(ea_i)$. Applying \eqref{e:reg} and maximizing
over the permitted sets yields
\begin{equation}\label{e:heightbounds}
        T\lesssim W(t)\lesssim t T\log(eT).
\end{equation}
For $p_0\le p<\infty$ we take $t=p\log(epT)$. The upper bound in
\eqref{e:heightbounds} ensures that Proposition~\ref{p:constrained}
applies with
absolute $B$, giving $v=\VP_{\mathcal A}(t)\asymp W(t)$.

We compare this fixed height with the radius-dependent cap for
$s=M_p(\mathcal A)$. By \eqref{e:heightbounds}, $p\log(epv)\lesssim t$.
At $r<1/v$ the cap defining $v$ is inactive, while at $r\ge1/v$ the cap
in \eqref{e:rate} is at most $p\log(epv)$. Thus $s\lesssim_{p_0} v$. In
the other direction we first use $T\lesssim v\le
t\VP_{\mathcal A}(1)\lesssim_{p_0}t s$ from \eqref{e:rate}. With
$y=\log(epT)$ and $t=py$ this reads
$y\le\log(C_{p_0}ep^2s)+\log y$. Since $\log y\le y/2$ for $y\ge1$,
we obtain $\log(epT)\lesssim_{p_0}\log(eps)$.

If the common prior lemma applies, we can conclude $v\lesssim s$
directly from \eqref{e:growthup}. In the remaining case we have $s\ge2$
and $p\log s<2s$, so the logarithmic estimate gives
\[
 t\lesssim_{p_0}p\log(eps)\lesssim_{p_0}(p-1)\log s .
\]
Consequently \eqref{e:growthup} bounds $g_{\mathcal A}(r)$ by $O(sr)$ up
to radius $c_{p_0}t/s$. Beyond it the cap $t$ itself is $O_{p_0}(sr)$,
proving $s\asymp_{p_0} W(t)$. For pure privacy, \eqref{e:heightbounds}
permits us to use $B=2$ in \eqref{e:constrained} for all sufficiently
large $t$. We may then let $t\to\infty$ since the sums and maxima are
finite.

To recover the integer for the product, we specialize to $p=2$ and use
\eqref{e:reg} to replace $2\log(2eT)$ by $H=\log(eT)$. For a single
factor the formula just proved gives $\VP_i(\log(ea_i))\asymp
a_i\log(ea_i)$. Since the common height $H$ is at least $\log(ea_i)$ for
every factor, another application of \eqref{e:reg} yields
\[
          a_i\log(ea_i)\lesssim\VP_i(H)\lesssim H a_i .
\]
Maximizing the sums gives $D\lesssim M_2(\mathcal A)\asymp W(H)\lesssim
H T$. As $D\ge T$, we have $\log(e M_2(\mathcal A))\asymp H$, so
inverting Theorem~\ref{t:main} gives the claimed bounds on $k_*(\mathcal
A)$.
\end{proof}

\section{Points and lines}\label{s:lines}

We can now compute the entries of Table~\ref{tab:planes}. On a single
plane, both classes have log expansion $O(r)$ at small radii, uniformly
in $q$. The difference appears when a whole plane can be replaced. At
that radius the line class has log expansion of order $\log q$, a
quantity that the cost of learning a single plane barely reflects.

\begin{proposition}[Growth profiles of points and lines]\label{p:planes}
Let $q$ be a prime power. On $\F_q^2$ let $\mathcal P_q$ mark one point
in each of two fixed disjoint $q$-element sets, and let $\mathcal L_q$
mark the graph of an affine map $x\mapsto ax+b$. Then
\begin{equation}\label{e:planeweights}
     \VP_{\mathcal P_q}(t)\asymp 1,\qquad
     \VP_{\mathcal L_q}(t)\asymp\min\{t,\log(eq)\}
                    \qquad(1\le t\le\infty).
\end{equation}
For integers $d\ge1$ and $0\le b\le d$, let $\mathcal H_{d,b,q}$ be the
independent product of $b$ line classes and $d-b$ point classes on
disjoint planes. It has $q^{2d}$ concepts on $dq^2$ points and
\[
        \vc(\mathcal H_{d,b,q})=\ld(\mathcal H_{d,b,q})=2d .
\]
For each $p_0>1$, uniformly over $p_0\le p\le\infty$,
\begin{equation}\label{e:planes}
   M_p(\mathcal H_{d,b,q})\asymp_{p_0}
            d+b\min\{\log(eq),p\log(epd)\},
\end{equation}
where the second argument of the minimum is infinite for pure privacy. If
$q\ge d$, then $k_*(\mathcal H_{d,b,q})\asymp d/\log(ed)+b$.
\end{proposition}

\begin{proof}
For $\mathcal P_q$, an improper predictor need only include the two
marked points among its positives without adding too much negative
mass. Label each point one independently with probability
$\gamma=1/1024$. On any given sample the probability of including
all its positive points is at least $\gamma^2$. Conditional on doing so,
the expected mass of false positives is at most $\gamma$, so with
unconditional probability at least $\gamma^2/2$ the loss is at most
$2\gamma$.
Averaging over any set of samples gives one predictor fitting this
fraction of the set, so Lemma~\ref{l:iterate} with $\alpha=1/64$ gives
$g_{\mathcal P_q}(r)\lesssim r$ at every radius.

For a line, the same guess works if most of the positive mass is
concentrated at one point. Let $b(P)$ be the least mass we must
delete from a sample $P$ to leave at most one distinct positive, so
\[
       b(P)=\min_z P\{\text{positive and at a point other than }z\}.
\]
Let $S$ be a set of full line samples and put $a=1/512$. If at least
half of $S$ has $b(P)<a$, require the random predictor to cover just
the most frequent positive point, when one exists. Some realization
then fits a fraction at least $\gamma/4$ of $S$ to error
$a+2\gamma<1/128$. Iteration again gives $\log K_{1/64}(S,r)\lesssim r$.

Otherwise we group the samples with $b(P)\ge a$ by their unique line
$f$, writing $A_f$ for the corresponding group. Any sample within
distance $a/2$ of a member of $A_f$ retains two distinct positive points
of $f$ and hence, by realizability, is fitted exactly by $f$. The
neighborhoods $A_f^{a/2}$ are therefore disjoint. As
$\sum_f|A_f|\ge|S|/2$, some nonempty group satisfies
$|A_f^{a/2}|\le2|A_f|$. For $r\le a/2$ we can take $\lfloor
a/(2r)\rfloor$ steps of radius $r$ from this group while remaining
inside $A_f^{a/2}$. Every intermediate set is fitted by $f$, yet the
size at most doubles over all these steps. It follows that
\[
       g_{\mathcal L_q}(r)\lesssim r\qquad(0<r\le a/2)
\]
uniformly in $q$. At larger radii the cap alone gives a contribution of
$O(t)$ in \eqref{e:V}. Even without a cap, one of the $q^2$ lines fits
at least a $q^{-2}$ fraction exactly, so iteration gives $\VP_{\mathcal
L_q}(\infty)=O(\log(eq))$.

It remains to see how much expansion a whole plane can supply. A
sample consisting of all the positives on a line identifies that line
uniquely, yet the constant one predictor fits \emph{all} these samples.
Following the hidden-bit construction of Stemmer and Tsfadia \cite{st},
we add a parallel line of negatives. Specifically, $P_f$ draws $x$
uniformly and displays either $(x,f(x))$ labeled one or $(x,f(x)+1)$
labeled zero, each with probability $1/2$. Both labels agree with the
graph of $f$, and the positives determine it.

For a fixed predictor $g$ and a uniformly random $f$, the conditional
loss at first coordinate $x$ is
\[
      Z_x=\tfrac12\big(1-g(x,f(x))+g(x,f(x)+1)\big).
\]
Since translation by one preserves the uniform law, $\E Z_x=1/2$. The
values of $f$ at two distinct inputs determine its coefficients
bijectively, so these values are independent and uniform. Thus the $Z_x$
are pairwise independent, and Chebyshev's inequality applied to their
average gives
\[
  \E_f\ell_{P_f}(g)=\tfrac12,\qquad
  \operatorname{Var}_f\ell_{P_f}(g)\le1/(4q),\qquad
  \Pr_f\{\ell_{P_f}(g)\le 1/4\}\le4/q.
\]
Now take any subset of the $q^2$ samples with conflict at most $1/64$.
Its pooled majority has loss at most $1/4$ on at least $15/16$ of that
subset, so the subset occupies at most a $64/(15q)$ fraction of all
samples. Since at radius one it reaches every sample, $g_{\mathcal
L_q}(1)\gtrsim\log q$ for large $q$. The additive one in \eqref{e:V}
covers bounded $q$, proving \eqref{e:planeweights}.

For the dimension calculation, a line block shatters two points with
distinct first coordinates, and a point block shatters a pair with one
point in each designated set. These choices are independent across
planes. An online learner can remember all positive examples and
predict zero wherever the label is still undetermined. Two
distinct positives determine a line, while a single positive in a
designated set determines the choice there. Thus we make at most two
mistakes per plane, which bounds the depth of a shattered query tree
since we could always follow the branch opposite to our prediction.

The small-radius bounds and \eqref{e:intro} give $M_2=O(1)$ on either
kind of plane. Hence each contributes $\Theta(1)$ to $T$ in
Theorem~\ref{t:assemble}, and we can evaluate \eqref{e:planeweights} at
the common height prescribed by \eqref{e:readout}. Replacing $T$ by $d$
via \eqref{e:reg} proves \eqref{e:planes}. When $q\ge d$, the cost at
$p=2$ lies between constant multiples of $d$ and $d\log(ed)$, so its
logarithm after adding one is of order $\log(ed)$. Inverting
Theorem~\ref{t:main} gives the stated value of $k_*$.
\end{proof}

Varying $b$ interpolates between the two rows of Table~\ref{tab:planes}
while keeping both dimensions and the class size fixed.

\subsection{A direct witness for products of lines}
The product theorem gives the order of $k_*$ without exhibiting a
set of samples that witnesses it. For lines we can write down such a
set. Resample the line on one plane, holding the others fixed. A
predictor that does well on most of a given collection is unlikely to
do well again on the resampled plane. The following observation
converts this probability into a count. We state it with conditioning
so we can use it again for thresholds.

\begin{lemma}[Resampling]\label{l:refresh}
Let $X$ take values in a finite set, let $R=R(X)$, and suppose
$P=P(X)$ is uniform on a finite set $S$. Given $R$, let $X'$ be
an independent copy of $X$. Suppose $\dd(P(X),P(X'))\le r$ almost surely.
If $Z=Z(X)\ge0$ satisfies $\E[Z\mid R]\le\eta$, then for any
$A\subseteq S$,
\[
        \E\bigl[Z\ind_{\{P\in A\}}\bigr]
                  \le\eta\,|A^r|/|S|.
\]
\end{lemma}
\begin{proof}
Write $P'=P(X')$. The inclusion $\{P\in A\}\subseteq\{P'\in A^r\}$
lets us use the conditional independence of $P'$ and $Z$ given $R$. Thus
\[
 \E[Z\ind_{\{P\in A\}}]
 \le \E\bigl[\E[Z\mid R]\Pr(P'\in A^r\mid R)\bigr]
 \le \eta\Pr(P'\in A^r).
\]
Since $P'$ has the same law as $P$, the last probability is $|A^r|/|S|$.
\end{proof}

On $d$ planes take the equal mixture of the laws $P_{f_i}$, a full
sample of length $2dq$. Its positives recover the maps, so independent
uniform maps give a uniform choice from a set of distinct tables. For
any nonempty subset $A$ of conflict at most $1/64$, let $g$ be its
pooled majority. Calling a plane successful when $g$ has loss at most
$1/4$ on it, we find that the mean fraction of unsuccessful planes over
$A$ is at most $4/64$.

For each $i$ return to the uniform law on the entire set of tables.
Conditional on all maps except $f_i$, the probability of success on
plane $i$ is at most $4/q$. Resampling $f_i$ moves at most $1/d$ of
the sample, so Lemma~\ref{l:refresh} applied to the success indicator
and averaged over $i$ gives
\[
              \frac{15}{16}|A|\le\frac4q |A^{1/d}|.
\]
For $q\ge d$ this is expansion by at least $15d/64$, so for large $d$
the integer $k=\lfloor d/5\rfloor$ works at radius $1/k\ge1/d$. These
samples alone certify the line lower bound.

Even the \emph{exact} values of the integers $k_*$ of the factors
cannot determine the cost of a product up to constants. Indeed,
$k_*(\mathcal L_q)$ stays bounded, so some value occurs for infinitely
many field sizes. Fix one such $q_0$ and for each $d$ choose another
such $q\ge d$. The $d$-fold products have identical lists of integers,
yet by \eqref{e:planes} their costs $M_2$ are of order $d$ over
$\F_{q_0}$ and $d\log d$ over $\F_q$. The resampling calculation
locates the lost information. A change costing radius one on one
plane costs only $1/d$ in the product, where the cap has risen from
one to $\log(ed)$.

The same pair of field sizes gives different maximizing sets in
Theorem~\ref{t:assemble}. Let the permitted sets be the matchings of $d$
disjoint paths of three edges each. Assign $\mathcal L_{q_0}$ to the two
outer edges of each path and $\mathcal L_q$ to the middle edge, on
separate domains. All edges have the same integer $a$. The unique
matching maximizing the first sum takes both outer edges on each path,
giving $T=2ad$ and $H=\log(2e\,ad)$. Since $q\ge d$,
\eqref{e:planeweights} gives weight $\Theta(\log d)$ to each middle edge
at height $H$, while the two outer weights on each path sum to
$O_{q_0}(1)$. For large $d$ the second maximum selects precisely the
middle edges.

\section{Thresholds on a finite chain}\label{s:ordered}

For $0\le c\le N$ let $h_c(i)=\ind_{\{i\le c\}}$ on $[N]$, and put
$\mathcal T_N=\{h_c:0\le c\le N\}$. Thus both the empty and the full
segment are available. The VC dimension is one for every $N\ge1$.
The growth curve, on the other hand, records successive logarithms of
$N$ at successively smaller radii.

\begin{theorem}[Thresholds]\label{t:ordered}
For $N\ge2$ let $l_0=N$, $l_{i+1}=\max(1,\log_2 l_i)$,
$u=1+\log^*N=1+\min\{i:l_i=1\}$ and $F_j=l_j+\log(ej)$.
For each fixed $0<\alpha<1/2$ and every integer $1\le j\le u$,
we have
\[
 \log\G_\alpha(\min(1,C_\alpha/j))\gtrsim_\alpha F_j,\qquad
 \log\G_\alpha^{\fit}(c_\alpha/j)\lesssim_\alpha F_j .
\]
The lower bound is witnessed by full samples, while the upper bound
allows blanks. Consequently, uniformly for $p_0\le p\le\infty$ with
$p_0>1$,
\[
 M_p(\mathcal T_N)\asymp_{p_0}
        \max_{1\le j\le u} j\min\{F_j,p\log(e p j)\}.
\]
At $p=\infty$ the minimum is interpreted as $F_j$.
For fixed $1<p<\infty$ we have $M_p(\mathcal T_N)\asymp_p u\log(eu)$.
\end{theorem}

At fixed $1<p<\infty$ the upper bound of Cohen et al.\
\cite[Theorem~3.9]{clnss} is $O_p(u\log^2(eu))$ at our slack. The
factor $\log(eu)$ that remains here comes from the last scale $j=u$.
It is needed even when the learner may output a nonmonotone predictor.

To see where the lower bound might come from, divide an ordered sample
into $m$ blocks of equal mass, the first half positive and the rest
negative. A good predictor must have quite different averages on the
two halves. Consequently the sum of the absolute changes in its mean
from one block to the next is large. We will arrange that, for a fixed
predictor, each of these changes is small in expectation, even after
we reveal enough of the sample to locate it within edit radius
$4/m$. Lemma~\ref{l:refresh} will then give expansion.

For the upper bound we use the reduction to interior points
\cite{bnsv} and the binary tree embeddings of \cite{klmns,clnss}.
One step replaces the ordered domain by a set of logarithmically many
depths. We need distributions on accurate cuts throughout a ball, all
dominated by a single measure at its center. Losing even a constant
factor of mass at each recursive step would put a term of order $j$
in the logarithm of that measure. The bound we need is only logarithmic
in $j$ once the final domain is small.

\subsection{Random offsets for consecutive blocks}\label{s:offsets}

The shifts of two consecutive blocks should be large on the scale of
those blocks but small compared with the lengths of the intervals
that follow. We build the blocks in reverse order, using exponentially
larger gaps at each stage. Fix even integers $m\ge4$ and $a\ge20$ with
$M=2^a\ge(16m)^2$. Put $B=4a$, $N_{m+1}=B$ and
$N_i=2^{4N_{i+1}}$ for $i=m,\ldots,1$. For now assume $2N_1\le N$.
We will choose $m$ and $a$ in terms of $j$ after estimating expansion.

Write $U(x,t)$ for the uniform law on $t$ consecutive integers starting
at $x$. We draw independent offsets $X_i\sim U(B,N_i)$ for $i\le m$ and
set $X_{m+1}=B$. Of the $m-i+1$ blocks at level $i$, the first is a
short interval starting at $X_i$. We obtain each subsequent block by
replacing every integer $k$ in the corresponding block one level below
by an interval starting at $X_i+2^k$. In terms of probability measures
this gives
\[
 Y^i_1=U(X_i,2^{X_{i+1}}/M),\qquad
 Y^i_{h+1}=T_iY^{i+1}_h,\qquad
 T_i(k)=U(X_i+2^k,2^{k-2}) .
\]
Here $1\le h\le m-i$ and $T_iY$ denotes the mixture $\sum_k Y(k)T_i(k)$.

Since $X_i\le B+N_i-1$ and an index below $2N_{i+1}$ gives an offset
less than $2^{2N_{i+1}+1}$ from $X_i$, induction puts all blocks at
level $i$ in $[X_i,2N_i)$. The rows of $T_i$ are disjoint and increasing
in $k$, and those we use start strictly after the first block since
$k\ge X_{i+1}$. We give each top-level block $Y_h=Y_h^1$ weight $1/m$.
Labeling the first half one and the rest zero thus gives a realizable
observation $P$.

The distinct choices of offsets yield distinct observations. Splitting
$P$ in order into $m$ equal masses reveals $X_1$ as the minimum of the
first block. Knowing $X_1$, we can read off the blocks at level two from
the masses that the remaining blocks assign to the disjoint rows of
$T_1$. Repeating this argument recovers every offset, so $P$ is uniform
on a set $S$ of distinct rational observations.

Fix $i<m$ and all offsets except $x=X_i$ and $z=X_{i+1}$. The
next offset fixes the scale $A=2^{X_{i+2}}$. We will vary $z$ over a
range of length $W=A/\sqrt M$, much longer than the first block of
length $w=A/M$ at level $i+1$, yet short compared with $A$. Partition
the range of $z$ into intervals of length $W$. For each such interval
with left endpoint $z_0$, partition the range of $x$ into intervals
of length $L=2^{z_0+A/2}$. Call the resulting rectangles cells. They
are all
complete, since $W$ and $L$ are powers of two and the bounds
$A\le\sqrt{N_{i+1}}$ and $z_0<2N_{i+1}$ imply $W\mid N_{i+1}$ and $L\mid
N_i$.

Conditional on these fixed offsets and the cell, $x$ and $z$ are
independent and uniform on their respective intervals. Only three
blocks can move appreciably.
\begin{itemize}
\item Blocks strictly before $i-1$ use neither offset. We charge the
full mass of blocks $i-1,i,i+1$ whenever present, at a cost of at most
$3/m$.
\item Later blocks pass through rows of $T_{i+1}$ with indices at least
$X_{i+2}$, hence lengths at least $A/4$. Shifting $z$ costs at most
$4W/A$ in total variation. For either value of $z$ the next rows, in
$T_i$, have indices at least $z_0+A$, so shifting $x$ costs at most
$4L/2^{z_0+A}$.
\end{itemize}
Since the earlier kernels contract total variation and the later blocks
have total weight at most one, the latter contribute at most $4/\sqrt
M+4\cdot2^{-A/2}\le1/m$. Thus any resampling within the cell moves $P$
by at most $4/m$.

\subsection{A conditional bound on changes of the mean}

Fix a predictor $g$, write $s_h=\int g\,dY_h$ and let $R_i$ record
the other offsets and the cell of $(X_i,X_{i+1})$. We need a bound
uniform over these cells. We claim that
\[
           \E[|s_i-s_{i+1}|\mid R_i]\lesssim M^{-1/4}.
\]
Conditional on $R_i$, the kernels $T_1,\ldots,T_{i-1}$ are fixed, so
averaging $g$ through them gives a fixed function $\psi$ with values in
$[0,1]$. The only randomness left in $s_i$ and $s_{i+1}$ comes from
averaging $\psi(x+\cdot)$ against the two laws
\[
   \nu_z=U(0,2^z/M),\qquad
   \tau_z=\frac1w\sum_{k=z}^{z+w-1}U(2^k,2^{k-2}).
\]
Here $w$ is the length of the first block at level $i+1$. It is
important that we still have \emph{two} independent offsets. Averaging
over $x$ separates Fourier frequencies. Varying $z$ then limits the
fraction of scales at which any one frequency distinguishes the two
laws.

To use orthogonality without introducing boundary terms, suppose the
interval for $x$ starts at $x_0$ and work on the cyclic group with
representatives $x_0,\ldots,x_0+2L-1$. We extend $\psi$ by zero where
needed before making it periodic. Since $W+w+1<A/2$, both laws are
supported on offsets below $L$, so $x+y$ never wraps around when $x$
belongs to the original cell and $y$ to either support.

For a frequency $\xi\in(-1/2,1/2]$ of this group put $b_z(\xi)=\int
e^{2\pi\mathrm i\xi y}\,d(\nu_z-\tau_z)(y)$. Since the two laws have
equal mass, $b_z(0)=0$, and for nonzero frequencies we have the three
bounds
\[
   |b_z(\xi)|\lesssim
         \min\{1,|\xi|2^{z+w},M2^{-z}/|\xi|\}.
\]
The unit masses give the constant bound. When the character varies
little over both supports, subtracting one from it gives the second
bound by the largest offset. For the third, summing the geometric series
bounds the average character in modulus on $b$ consecutive integers by
$1/(2b|\xi|)$, and all the intervals have length at least $2^z/M$.

For $\xi\ne0$ let $v=\log_2(1/|\xi|)$. The second bound decays
geometrically as $z$ decreases below $v-w$, and the third decays
geometrically as $z$ increases above $v+a$. This leaves only $w+a+2$
possible integers on which we need the constant bound. Since $z$ is
uniform on $W$ integers and $A\ge M^4$, summing the two tails gives
\[
      \sup_\xi\E_z|b_z(\xi)|^2
               \lesssim (w+a+2)/W\lesssim M^{-1/2}.
\]
Applying Plancherel with normalized Fourier coefficients now gives
\[
 \E_z\frac1{2L}\sum_{x=x_0}^{x_0+2L-1}
       \left|\int\psi(x+y)\,d(\nu_z-\tau_z)(y)\right|^2
     =\sum_\xi|\widehat\psi(\xi)|^2\E_z|b_z(\xi)|^2
     \lesssim M^{-1/2}.
\]
Here $\sum_\xi|\widehat\psi(\xi)|^2\le1$ since $0\le\psi\le1$. The
conditional law of $x$ uses just the first half of this group, so its
second moment is at most twice the displayed bound. Cauchy--Schwarz
gives the claimed conditional first moment.

Fix a nonempty $D\subseteq S$ with $c(D)\le\alpha$, and take $g$ to
be its pooled majority. On each observation, the difference of the
two half averages is at most the range of the block means, hence at
most their total variation. Thus
\[
 \sum_{i=1}^{m-1}|s_i-s_{i+1}|
   \ge \frac2m\sum_{h\le m/2}s_h-\frac2m\sum_{h>m/2}s_h
   =1-2\ell_P(g).
\]
Although $g$ was chosen using $D$, it is now a fixed function. We
must still average the single-change estimate under the uniform law
on a cell. Conditioning on $P\in D$ could destroy the independence of
$x$ and $z$. Instead, apply Lemma~\ref{l:refresh} with
$Z=|s_i-s_{i+1}|$ and $R=R_i$. It bounds $\E[Z\ind_{\{P\in D\}}]$ by
a constant times $M^{-1/4}|D^{4/m}|/|S|$. Summing over $i$ and using
the mean loss bound on $D$ yields
\[
           (1-2\alpha)|D|\lesssim m M^{-1/4}|D^{4/m}|.
\]

We can now see the tradeoff in choosing $m$. The radius $4/m$
requires order $j$ blocks, but every block uses one level of the
exponential recursion. Taking about half as many blocks as $j$ leaves
enough levels to choose $a$ large. For large $j\le u$ take
$m=2\lfloor j/4\rfloor$ and the largest even $a\le l_m/32$. Since
$l_{j-2}>1$, each of the $j-2-m$ backward steps from $l_{j-2}$ to $l_m$
exponentiates with base two. Thus $l_m\ge l_j$ and $l_m/\log(ej)$ tends
to infinity uniformly as $j$ grows. In particular $M\ge(16m)^2$ and
$l_m\ge4B+4=4N_{m+1}+4$. To check that the construction fits in the
domain, we work backwards using
\[
 l_i\ge4N_{i+1}+4\quad\Longrightarrow\quad
 l_{i-1}=2^{l_i}\ge16N_i\ge4N_i+4 .
\]
Thus $2N_1\le N$, and the expansion estimate gives log growth at least
$a(\log 2)/4-\log m-O_\alpha(1)=\Omega_\alpha(F_j)$ at radius
$4/m\le16/j$.

For bounded $j$ we may increase $C_\alpha$ and use radius one. In a
binary search tree of depth $\lfloor\log_2(N+1)\rfloor$ on the possible
cuts, each path gives a realizable table with equal mass on its labeled
queries. Distinct paths disagree at the first split. Along a uniform
path any fixed predictor has independent fair error bits, since after
every prefix the next branch is still fair. In a set of conflict at most
$\alpha$, at least a fraction $1-2\alpha/(\alpha+1/2)>0$ of the paths
have loss at most $(\alpha+1/2)/2$ under the pooled majority. By
Hoeffding's inequality such a set occupies a fraction of all paths that
decays exponentially in the depth. This gives log growth
$\Omega_\alpha(\log N)$ for large $N$, while for bounded $N$ two
opposite labels at one point already give expansion by two.

\subsection{A common measure for nearby cuts}

A positive example at $i$ requires the cut to be at least $i$,
whereas a negative one requires it to be at most $i-1$. The constraints nearest
a realizing cut are the ones we can least afford to ignore. Place
positive mass at the corresponding lower endpoints $i$, add mass
$\alpha$ at zero and keep the rightmost $\alpha$ units. Place negative
mass at the upper endpoints $i-1$, add mass $\alpha$ at $N$ and keep
the leftmost $\alpha$ units. Split boundary atoms as needed. Denote
the sum of these two tails by $D_P$.

Consider a cut in the closed interval spanned by
$\operatorname{supp}D_P$. If it lies to the left of a realizing cut, it
can miss only positives, all of whose missed mass lies in the retained
right tail. The left tail gives the symmetric bound for a cut to the
right. The construction is also stable under changes to $P$. We have
\[
              |D_P|=2\alpha,\qquad
              \|D_P-D_Q\|_1\le4\dd(P,Q).
\]
To prove the second assertion, observe that inserting mass $b$ displaces
at most $b$ of a retained tail at $\ell_1$ cost at most $2b$. Passing
through the coordinatewise maximum of $P$ and $Q$ and summing over the
two labels gives the inequality.

Call a position \emph{interior} to a measure if it lies in the closed
interval spanned by its support. Choosing an interior point is easy
for any one measure. The leftmost occupied position, for instance,
always works. But take a center with all its mass at $N$. Moving an
arbitrarily small amount to a single position on its left can force
this rule to return \emph{any} earlier position. Thus even in a tiny
ball the sum of the largest output probabilities is $N+1$.

We will make this sum much smaller by randomizing the cut. Each step
replaces the ordered domain by the depths of a binary tree. We can
afford $t$ reductions if the radius is of order $\alpha/t$, since each
step will use only a constant multiple of the radius in mass.

\begin{lemma}[A simultaneous bound for cut distributions]\label{l:cuts}
Fix $0<\alpha<1/2$ and an integer $t\ge1$, and put
\[
    h=\frac{\alpha}{100(t+1)},\qquad n_0=N+1,\qquad
    n_{i+1}=1+\lceil\log_2 n_i\rceil.
\]
For each measure $D$ of mass $2\alpha$ on the $n_0$ positions there is
a distribution $Q_D$ on its interior positions. At every center $D_0$
of the same mass the family satisfies
\[
   \sum_z\sup_{\|D-D_0\|_1\le h} Q_D(z)
                \ \le\ C(t+2)^5\bigl(2t/(3h)+n_t\bigr).
\]
\end{lemma}

\begin{proof}
Follow the heavier child down a binary tree and record how much mass
leaves the path at each depth. The new ordered domain is the set of
depths. Two nearby measures might send the path in opposite directions
at a near tie. When this happens, the part below the split will be
light enough to discard. At the other end of the path, near the root,
we will remove a random amount of mass. This second trim is what keeps
the cost of comparison polynomial in $t$. Each time we pay for a
discrepancy between the measures we also remove it, so it cannot be
charged again at the next depth.

\paragraph{Projection onto the path.}
There are two orders to keep track of. The leaves at the current call
are ordered by the positions they represent, whereas the positions for
the next call are ordered from the root down. Starting with call zero,
at call $i$ we place the $n_i$ positions from left to right at the
leaves of a complete binary tree of height $\lceil\log_2 n_i\rceil$,
padding on the right with empty leaves. From the root we follow the
heavier child at each node, breaking ties to the left. We number the
path nodes starting with one at the root, so that a node at graph
distance $d$ from the root has number $d+1$. Each off-path leaf projects
to the number of the node where it leaves the path, and we record
whether it leaves to the left or to the right. The terminal leaf
projects to its own number and is assigned to the left by convention.
Thus each of the $n_{i+1}$ possible exit depths has one side associated
with it.

The recursion stops early if a leaf has mass at least $4h$ or an internal
node has two children of mass at least $4h$ each. In the first case we
can return the leaf, and in the second the last leaf of the left child,
since it lies between two positive masses. At every call before $t$ we
check these conditions before projecting and use fixed priorities among
eligible answers. At call $t$ we simply return the leftmost position of
positive mass.

If we continue, every projected atom has mass below $4h$. For the
return from the recursion we need to remember a side on which some
mass has already left the path. Use the shallowest $14h$ units as a
core, splitting the last atom if necessary. With $\lambda=\log(t+2)$,
choose a side $s$ with weight $\exp(\lambda M_s/h)$, where $M_s$ is
the core mass on that side, allowing only sides with $M_s>0$.
Independently draw $a$ with density proportional to
$\exp(-\lambda|a/h-22|)$ on $[20h,24h]$. Remove the shallowest $a$
and deepest $12h$ units of the projection and recurse on the remainder.

The gaps between these numbers serve two purposes. A trim of at least
$20h$ clears the $14h$ core by more than the mass of one projected
atom. Later we will match the trim to one at the center of the ball.
A shift of at most $h$ takes $[20h,24h]$ into $[19h,25h]$, still
leaving more than $4h$ between the core and the retained part.
Even the larger trim removes at most $25h+12h=37h$ per call, out of
an initial $2\alpha=200(t+1)h$.

Suppose the recursive answer $j$ is interior to the retained projection.
We return the extreme leaf on side $s$ of the subtree rooted at path
node $j$. Indeed, a positive mass left the path on side $s$ strictly
before $j$, and some mass left at or after $j$ (including the possible
terminal leaf). The latter mass lies in the subtree. Its extreme leaf
on side $s$ lies between these two masses, so the returned position is
interior and cannot be padding.

\paragraph{A dominating measure at the center.}
We cannot know at the center $D_0$ when a nearby recursion will stop.
For each possible stopping time $i\le t$ we therefore start at $D_0$ and
make $i$ descents ignoring the stopping tests. We allow both sides even
if one has zero core mass and enlarge the density interval to
$[19h,25h]$. At time $i<t$ we put one unit of mass at every answer that
qualifies with threshold $3h$ in place of $4h$. To count these answers,
consider the subtree of nodes of mass at least $3h$. Its terminal nodes
have disjoint masses of total at most one, and its branching nodes are
fewer than its terminal nodes. Thus there are at most $2/(3h)$ answers.
At time $t$ we count all $n_t$ positions.

We lift each unit of mass back through the saved paths and sides,
replacing a padded answer at any step by the last valid position.
Averaging over the choices and summing over $i$ gives a measure
$\Lambda_{D_0}$ of mass at most $2t/(3h)+n_t$. We will show that
\[
         Q_D(z)\le C(t+2)^5\Lambda_{D_0}(z)
          \qquad(\|D-D_0\|_1\le h).
\]
We match each history of the actual recursion to a history at the
center. A bound of $h$ on each shift of the shallow trim would be too
expensive. The next claim gives that bound on the \emph{sum} of the
shifts.

\begin{claim}
A continuing call at distance $d'\le h$ from the comparison call
can be matched to one with the same chosen side. The next distance
is at most $d'-e'$ for some $e'\ge0$, the shallow trim changes
by at most $e'$, and both calls lift every actual recursive
answer to the same leaf.
\end{claim}

\noindent\emph{Proof of the claim.}
Suppose the measures at a continuing call from $D$ and its comparison
call from $D_0$ are at $\ell_1$ distance $d'\le h$. If the paths
diverge, consider the first node where they do so. Its lighter child in
the actual call has mass below $4h$ since the call continued. Reversing
the order of the two child masses costs at least their difference in
$\ell_1$, so the heavier child has mass at most $5h$. The whole node
then has mass at most $10h$ in either call.

All mass in the divergent node lies among the deepest $12h$ units of each
projection, well past the shallow cores. For the comparison, send that
entire node to a single atom at its depth on both sides. This gives a
common projection map, which contracts $\ell_1$ distance. The merger
leaves both cores unchanged and the deep trim removes the merged atom in
full. Thus it also leaves both retained measures unchanged. Every actual
interior answer lies on the shared prefix and lifts by the same rule in
both calls. When the paths agree we use their common projection directly.

Write $U,V$ for the two projected measures, merging the divergent
node when necessary. The key is to remove the same \emph{fractions}
of the two measures before removing an equal amount from each.
Let $c_j$ select the shallowest $14h$ units of $U$, with ones before
the possibly split atom and zeros after it. Use these same fractions
on $V$ and match $a$ to $a'$ by putting
\[
  e'=\sum_j c_j|U_j-V_j|,\qquad
  a'=a+\sum_j c_jV_j-14h .
\]
The shift $|a'-a|\le e'\le h$ puts $a'$ inside the enlarged interval.
Removing the matched fractions leaves distance at most $d'-e'$ because
\[
     \sum_j (1-c_j)|U_j-V_j|=\|U-V\|_1-e'.
\]
By the choice of $a'$ the remaining shallow trim is now $a-14h$ on both
sides, and we remove $12h$ at the deep end on each side as well.

These last two operations contract $\ell_1$ even though the total
masses may differ. Indeed, let $T_b$ trim the first $b$ units. Its
$j$th coordinate $\min(U_j,[\sum_{i\le j}U_i-b]_+)$ is nondecreasing
in every coordinate of $U$, and $|T_b U|=[|U|-b]_+$. For the
coordinatewise maximum $W=U\vee V$ we thus have
$\|T_b W-T_b U\|_1\le |W|-|U|$, and likewise for $V$. Adding proves
contraction. Reversing the order treats the deep trim, so the next
distance is at most $d'-e'$.

Since we started at distance at most $h$, the successive $e'$ sum to at
most $h$. The distance at a stop is also at most $h$, so every answer
qualifying at threshold $4h$ is counted at threshold $3h$ at the center.
Together with agreement of the lifts on the common prefix, this proves
the claim.

\begin{claim}
Fix $i\le t$ and a sequence of $i$ sides. The joint density of the actual
history, including the event of stopping at $i$, is at most $C(t+2)^5$
times the density of the matched history in the comparison process run
for $i$ steps.
\end{claim}

\noindent\emph{Proof of the claim.}
We compare the two joint densities with respect to counting measure on
sides and Lebesgue measure on trims. We retain the indicator of the
actual stopping event, without dividing by its probability.

The same $e'$ that measures the shift of the shallow trim also controls
the choice of side. Matching the fractions changes the vector of core
side masses by at most $e'$ in $\ell_1$, and restoring the comparison
prefix to mass $14h$ costs at most another $e'$. Before excluding either
side, both the ratio of weights for a fixed side and the inverse ratio
of normalizers are thus at most $e^{2\lambda e'/h}$. Including the
eligibility restriction and the change of density interval gives
\[
 \frac{\Pr_{\rm actual}(s)}{\Pr_{\rm center}(s)}
 \le \frac{e^{4\lambda e'/h}}{1-e^{-14\lambda}},\qquad
 \frac{f_{\rm actual}(a)}{f_{\rm center}(a')}
 \le \frac{e^{\lambda e'/h}}{1-e^{-2\lambda}} .
\]
For the first denominator, a side of zero mass would have probability at
most $e^{-14\lambda}$ if permitted in the actual call. For the second
estimate we used the shift bound $e'$ and the ratio
$(1-e^{-3\lambda})/(1-e^{-2\lambda})$ of density normalizers. Over at
most $t$ calls the denominator corrections cost only a bounded factor
since $t e^{-2\lambda}\le1$. As the successive $e'$ sum to at most $h$,
the exponential factors together contribute at most
$e^{5\lambda}=(t+2)^5$.

Fix the sides. The path choices, stopping tests and core fractions
are Borel functions of the preceding trims, since they use finitely
many comparisons and arithmetic operations with the tie rules fixed
above. Thus each shift $a'-a$ is a Borel function of the earlier
trims. Extend it by zero off the admissible prefixes. The resulting
map on $\mathbb R^i$ has a Borel inverse obtained by subtracting the
shifts in order. Integrating from the last coordinate back to the
first, we have a translation at each step. The map therefore preserves
Lebesgue measure, in particular on the event of stopping at $i$.
This proves the claim.

Every history returning $z$ now maps injectively to a history counting
$z$ at the center, because the lifts use only common path prefixes.
Integrating the density bound and summing over stopping times and sides
gives the pointwise comparison. Since the same $\Lambda_{D_0}$ works
throughout the ball, we may take the supremum separately at every $z$
before summing, as required.
\end{proof}

\subsection{From the growth bounds to sample complexity}

\begin{proof}[Completion of Theorem~\ref{t:ordered}]
At $P$ the distribution $Q_{D_P}$ is supported on cuts of loss at most
$\alpha$, and the Lipschitz estimate for $D_P$ sends the ball of radius
$h/4$ into the ball of Lemma~\ref{l:cuts}. Integrating the level sets of
these probabilities as in \eqref{e:growthup} therefore gives
\[
 \log\G_\alpha^{\fit}(h/4)
       \le \log\bigl(C(t+2)^5(2t/(3h)+n_t)\bigr).
\]
The recurrences for $n_t$ and $l_t$ give $n_t\le 5+l_t$ by induction.
Taking $t=j$ makes the right side $O_\alpha(l_j+\log(ej))$, while
$h/4\ge c_\alpha/j$ for small enough $c_\alpha$. This proves the upper
bound at the stated radii.

It remains to check that no intervening radius gives a larger cost
in Theorem~\ref{t:rate}. Choose $c\le\alpha/2$ small enough for both
tolerances $\alpha$ and $\alpha/2$. For $c/u<r\le c$, the index
$j=\lfloor c/r\rfloor$ gives $r\le c/j$ and $1/r\lesssim_\alpha j$.
For $r>c$, one of the $N+1$ cuts fits at least a $1/(N+1)$ fraction
exactly, so the log growth is at most $\log(N+1)$, covered by $j=1$.

For $r\le c/u$ we can still use the estimate at $c/u$ by allowing some
extra error. On a fixed $S$ we take a compatible set minimizing
expansion at tolerance $\alpha/2$ and radius $c/u$. Its first $b=\lfloor
c/(ur)\rfloor$ enlargements by $r$ stay within the original
$c/u$-neighborhood, and every intermediate set is $\alpha$-compatible.
Thus the $b$th power of the minimum expansion at radius $r$ is bounded
by the original expansion at $c/u$. Taking logarithms and the supremum
over $S$ yields
\[
 \log\G_\alpha^{\fit}(r)\lesssim_\alpha b^{-1}F_u
                           \lesssim_\alpha ru\log(eu).
\]
Thus $j=u$ covers this contribution.

Conversely, for each $j$ we evaluate the lower estimate at
$r=\min(1,C_\alpha/j)$, where $1/r\asymp_\alpha j$ and for finite $p$
the cap is comparable to $p\log(e p j)$. Taking $\alpha=1/64$ gives the
asserted comparison uniformly in $p\ge p_0$. For fixed $1<p<\infty$, the
term $j=u$ gives the lower bound of order $u\log(eu)$ and the cap gives
the matching upper bound.
\end{proof}

For use in products, the following form of the threshold bound counts the
logarithms needed to reach a prescribed height.

\begin{corollary}[Threshold growth at a fixed height]\label{c:threshold}
For $N\ge2$ let $u$ and $l_i$ be as in Theorem~\ref{t:ordered}. For
$\log(eu)\le t\le\infty$, let $j\ge1$ be the first index with $l_j\le t$.
Then
\begin{equation}\label{e:threshold-height}
        \VP_{\mathcal T_N}(t)\asymp j\min\{t,\log_2 N\}.
\end{equation}
\end{corollary}
\begin{proof}
At $j=1$, expansion at radius one gives the lower bound, and iterating
from a cut fitting at least $1/(N+1)$ of the samples gives the upper
bound. For $j>1$, the last index before crossing the height satisfies
$l_{j-1}>t$, so the lower estimate there contributes
$\gtrsim(j-1)t\gtrsim jt$. At radius $c/j$ the individual-fit upper
bound at tolerance $1/128$ is $O(l_j+\log(ej))=O(t)$ on the logarithmic
scale. For smaller radii $r$, repeated enlargement as above bounds log
growth at tolerance $1/64$ by $O(rjt)$. For larger radii the cap $t$
suffices.
\end{proof}

\section{Threshold representatives for classes of VC dimension one}
\label{sec:vcone}

The number of concepts in a class of VC dimension one tells us
little about its order structure. Point functions and thresholds
can both have arbitrarily many concepts. We will show that once the
Littlestone dimension is specified, every such class has the same cost,
up to constants, as a particular threshold class. The comparison holds
at all heights needed for the product formula.

Recall that the Littlestone dimension is the largest depth of a
complete binary query tree in which every root-to-leaf answer sequence
is realized by a concept. We set it to infinity if the depths are
unbounded.

\begin{theorem}[Replacement by thresholds]\label{t:vcone}
Let $\vc(\cH)=1$ and let $L=\ld(\cH)$ be finite. Put
$u=2+\log^* L$ (with $\log^*1=0$), $\ell_1=L$ and
$\ell_{j+1}=\max(1,\log_2\ell_j)$. For $t\ge\log(eu)$, let
$j(t)$ be the first $j\ge1$ with $\ell_j\le t$. Then
\begin{equation}\label{e:treeheight}
   \VP_{\cH}(t)\asymp\VP_{\mathcal T_{2^L}}(t)
                 \asymp j(t)\min\{t,L\}.
\end{equation}
We have $k_*(\cH)\asymp u$ and, uniformly for $p\ge p_0>1$,
\[
    M_p(\cH)\asymp_{p_0} M_p(\mathcal T_{2^L})
            \asymp_{p_0} j(t_p)\min\{t_p,L\},\qquad
    t_p=p\log(epu).
\]
For pure privacy take $t_\infty=\infty$, giving $M_\infty\asymp L$.
If $L$ is infinite, so are $k_*$ and all these costs.
\end{theorem}

Binary search and the leaf count give
$\ld(\mathcal T_{2^L})=\lfloor\log_2(2^L+1)\rfloor=L$. Since
$\log_2(2^L)=\ell_1$, Corollary~\ref{c:threshold} gives the second
comparison in \eqref{e:treeheight}.

The restriction to VC dimension one is sharp. For fixed $1<p<\infty$
the cost here is of order $u\log(eu)$, whereas at VC dimension at most
two and Littlestone dimension at most $L$ it can reach order
$L\log L$. Indeed, Stemmer and Tsfadia \cite[Theorem~1.1]{st} give a
sequence requiring $\Omega(L\log L)$ examples at slack $1/(2n^{1.1})$.
By Lemma~\ref{l:slack} we can take a feasible length $n\ge3$ of order
$M_2$ at slack $n^{-2}\le1/(2n^{1.1})$. This gives the same lower
bound on $M_2$. The upper bound from Section~\ref{s:intro} and
Theorem~\ref{t:main} now give $k_*\asymp L$ for that sequence and the
claimed order for every fixed $p$ in this range.

\subsection{From a tree to a line}

\begin{proof}
Work first on a finite restriction of positive Littlestone dimension
$L$. Choose one row of the concept matrix and flip labels in the
columns where it has a one. The resulting zero row will certify one
of the four patterns in every pair of columns. The flips preserve
growth by relabeling samples, and tree depth by interchanging branches.
For the tree construction omit constant and duplicate columns. A
shattered path cannot query a constant or repeat a column under a
different name. We will restore the omitted columns in the prediction
rule.

Viewed as sets of rows, the positive supports of the columns are now
laminar. If two overlapped without either containing the other, their
intersection, their two differences and the zero row would realize all
four labelings of the corresponding columns. Ordering the supports by
containment and adjoining the whole set of rows as the root thus gives a
tree. The columns positive in any one row lie on a single path, which
may end before a leaf.

A single branch now recovers the iterated logarithms. On the
all-positive path of a shattered query tree of depth $L$, the queries
are distinct and their supports share a common row. By
laminarity they form a strictly nested chain. In decreasing order of
support, the zero row, the successive differences and the smallest
support realize all initial segments. Thus restricting to these columns
gives $\mathcal T_L$.

At large heights the chain alone can give only $O(\log(eL))$.
Use instead all the path samples from the binary search argument
in Section~\ref{s:ordered}, now on the whole shattered tree.
Each path puts mass $1/L$ on each labeled query, and the $2^L$ samples
are distinct since paths disagree at their first split. On a uniform
path a fixed predictor makes independent fair errors. In any subset of
conflict at most $1/64$ the pooled majority has loss at most $1/32$ on
at least half the paths, so a binomial tail bound limits the subset to a
fraction $2e^{-cL}$ of all paths. Since every nonempty subset reaches
all paths at radius one, using $\VP(t)\ge1$ for bounded $L$ gives
$\VP_{\cH}(t)\gtrsim\min(t,L)$.

Write $j=j(t)$. For $j\le2$ the path bound suffices, since
$j\min\{t,L\}\le2\min\{t,L\}$. If $j\ge3$, then $\log_2 L=\ell_2>t$. The
iterated logarithms for $\mathcal T_L$ start at $\ell_2$, so the first
index reaching $t$ is $j-1$. The height condition of
Corollary~\ref{c:threshold} holds since $1+\log^*L=u-1$. Thus
\[
 \VP_{\cH}(t)\ge\VP_{\mathcal T_L}(t)
    \gtrsim (j-1)\min\{t,\log_2 L\}=(j-1)t\gtrsim jt .
\]
The issue for the upper bound is how to order the rows economically.
In depth-first order each column support is an interval, but there can
be arbitrarily many rows even when $L=1$. We will let rows share a
position, at the risk of a small probability of a false positive for
each entry.

\begin{claim}
Fix a large integer $Q$ and put $C=8Q+2$. For the laminar matrix above
there is a random assignment of a point in $[C^L]$ to each row and an
interval to each column. For every positive entry the point lies in the
interval with probability one. For each negative entry this probability
is at most $1/Q$.
\end{claim}

\noindent\emph{Proof of the claim.}
Give each node rank equal to the Littlestone dimension of its set of
rows. A node of rank $k>0$ can have at most one child of rank $k$, since
querying membership in one such child would separate it from any other
and yield a shattered tree of depth $k+1$. Following the child of equal
rank for as long as possible gives a chain. We call the other child
subtrees \emph{exits}, counting a row ending on the chain as an exit of
rank zero. A rank-zero exit contains a single row. We place it at the
unique point $z$ of its allotted segment. If the exit represents a
column, we assign that column the interval $[z,z]$.

The chain could have arbitrarily many exits at a single position.
What limits the space we need is the number of \emph{positions} with
an exit of a given rank $h<k$. Choose one such exit at each of $b$
distinct positions. Since
membership in a chain node tests whether the exit is at or beyond that
node, we can binary search among $2^{\lfloor\log_2 b\rfloor}$ positions
and then ask $h$ further queries within the selected exit. Thus
$\lfloor\log_2 b\rfloor+h\le k$, and there are fewer than $2^{k-h+1}$
such positions.

Reserve $Q$ consecutive segments of length $C^h$ for each rank $h$
occurring at a position, ordering the groups by position and then by
rank. They fit in the block allocated to the chain since
\[
             Q\sum_{h<k}2^{k-h+1}C^h\le C^k.
\]
Indeed, dividing the sum by $C^k$ bounds the ratio by
$2Q\sum_{j\ge1}(2/C)^j=4Q/(C-2)$. Each exit chooses one of its $Q$
segments independently and uniformly, and we encode its subtree
recursively there. Give each chain node the suffix of the block
starting at its position. Its interval contains the points of all
its rows.

Consider a negative entry and follow the row and column until they first
separate in this recursion. If the column is a chain node and the row
exits earlier, the point lies outside the suffix. If they take different
exits, their segments can intersect only when the exits have the same
position and rank and make the same random choice. An error requires a
collision at this first separation, so its probability is at most $1/Q$
regardless of the number of levels.

For a fixed encoding let $z$ be the point of a row and $[a,b]$ the
interval of a column. In learning it is the \emph{column} that arrives
as a query. Thus the threshold tests must act on the endpoints, with
the row specifying their common cut. For $h_c(i)=\ind_{\{i\le c\}}$,
we have
\[
    \ind_{\{a\le z\le b\}}=h_{z-1}(a-1)\bigl(1-h_{z-1}(b)\bigr).
\]
Both tests use the cut $z-1$. When $a=1$ we use the fixed value
$h_c(0)=1$ in the Boolean rule, with no query at position zero. The cut
$c=0$ still gives the empty segment on the actual domain $[C^L]$.

In the normalized matrix, the point of any fixed realizer gives no
false negatives and expected false-positive mass at most $1/Q$.
Undoing a column flip exchanges the two kinds of error in that column
but preserves every error indicator. Thus for $Q\ge2/\tau$,
Markov's inequality gives total error at most $\tau$ with
probability at least $1/2$. Allowing the two threshold tests to choose
their cuts independently only enlarges this cover. The maps in
Lemma~\ref{l:randomcover} send each query to its two adjusted interval
endpoints, with any valid position used for an ignored endpoint. The
coordinate-dependent Boolean rule restores the fixed columns and label
flips.

The encoding used $C^L$ positions, whereas our representative has
$2^L$. This costs only a bounded number of iterations. After one
logarithm $N=C^L$ becomes $L\log_2 C$, and after a bounded number
of further logarithms it is at most $L$. One extra step
suffices for large $L$, and there are only finitely many remaining
values. Thus $1+\log^*N\le u+O_C(1)$, and the first index reaching $t$
is at most $j(t)+O_C(1)$. If necessary we raise $t$ to
$\max\{t,\log(e(1+\log^*N))\}$, which is $O_C(t)$ and can only decrease
the index. Applying Corollary~\ref{c:threshold} at this height gives
\[
      \VP_{\mathcal T_{C^L}}(t)
               \lesssim_C j(t)\min\{t,L\}.
\]
For finite $t$ the right side is $O_C(ut)\le e^{B t}$ for an absolute
$B$ once $Q$ is fixed.

The cover must work on every finite restriction. At positive depth $L'\le
L$, the construction uses only $C^{L'}\le C^L$ positions. At depth zero
the restricted class consists of one concept $h$. We take singleton
components and let the Boolean rule at $x$ return $h(x)$ regardless of
its two inputs. Lemma~\ref{l:randomcover} with success probability at
least $1/2$ now gives the upper bound. Letting $t\to\infty$ gives the
pure case.

The lower bound extends to arbitrary domains by restricting to the
finitely many queries of a depth-$L$ shattered tree. Infinite depth gives
arbitrarily long threshold restrictions after label flips, hence
$M_2=\infty$ by Theorem~\ref{t:ordered}.

For finite $L\ge2$, restriction to $\mathcal T_L$ gives $M_2\gtrsim
u\log(eu)$. For $L=1$ this follows from $M_2\ge1$. Conversely, set
$t=\log(eu)$ and $v=\VP_{\cH}(t)\lesssim u\log(eu)$ by
\eqref{e:treeheight}. At $r<1/v$ the cap $t$ is inactive, while at
$r\ge1/v$ we have $\log(e/r)\le\log(ev)\lesssim t$. Hence \eqref{e:intro}
gives $M_2\lesssim v$ and Theorem~\ref{t:main} gives $k_*\asymp u$.
Applying Theorem~\ref{t:assemble} to a single factor and replacing
$p\log(ep k_*)$ by $t_p$ via \eqref{e:reg} yields the stated costs for
both $\cH$ and its representative.
\end{proof}

\subsection{Products of trees of unequal depths}

For a product whose factors all have VC dimension one we can now do
the entire calculation from the Littlestone dimensions $L_i$. Suppose
these are finite, put $u_i=2+\log^*L_i$ and let $j_i$ be the index
function of Theorem~\ref{t:vcone} at depth $L_i$. In the notation of
Theorem~\ref{t:assemble} take
\[
 U=1+\max_{I\in\mathcal I}\sum_{i\in I}u_i,\qquad t=p\log(epU).
\]
Since $U\asymp T$, we may use height $t$ in \eqref{e:readout} by
\eqref{e:reg}. Each factor belongs to some permitted set, so
$t\ge\log(eu_i)$ for all $i$. Thus \eqref{e:treeheight} gives, uniformly
for $p\ge p_0>1$,
\begin{equation}\label{e:treesum}
   M_p(\mathcal A)\asymp_{p_0}\max_{I\in\mathcal I}
                  \sum_{i\in I}j_i(t)\min\{t,L_i\}.
\end{equation}
For pure privacy take $t=\infty$, so each summand is $L_i$. The passage
from \eqref{e:readout} to \eqref{e:treesum} compares maximum values up to
constants and gives no guarantee that the same sets attain them.

For example, give each edge $i$ of a finite graph a complete binary
tree of height $L_i\ge1$. A concept chooses a matching and marks a path
from the root to
any vertex in each selected tree. Queries test nonroot vertices for
membership. The vertex supports are laminar and the empty labeling is
allowed, so each factor has VC dimension one. Querying a child at each
fork gives depth at least $L_i$, and no all-positive branch can query
more than $L_i$ distinct vertices. To evaluate \eqref{e:treesum}, find
maximum-weight matchings with weights $u_i$ and then
$j_i(t)\min\{t,L_i\}$.

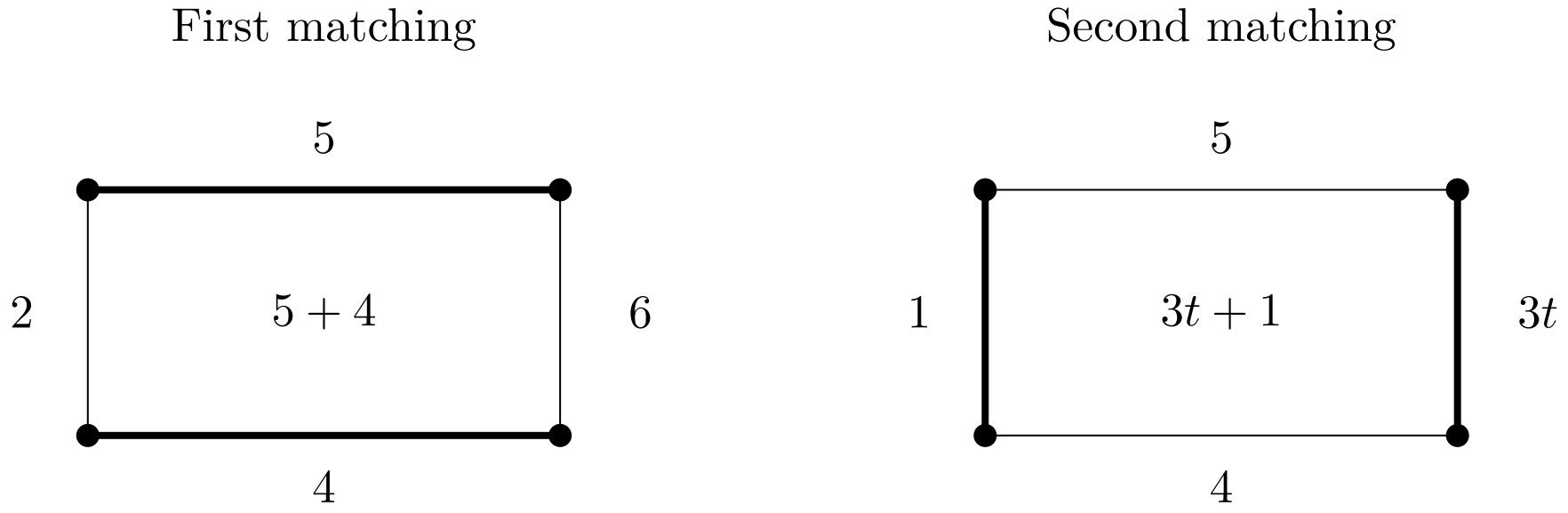
\begin{figure}[!ht]
\centering
\begin{tikzpicture}[x=1pt,y=1pt,font=\small]
 \foreach \X/\Top/\East/\Bottom/\West/\Sum/\T/\H/\V
   in {0/5/6/4/2/5+4/First/1.5/.38,190/5/3t/4/1/3t+1/Second/.38/1.5} {
  \begin{scope}[xshift=\X pt]
   \node at (50,86) {\T{} matching};
   \draw[line width=\H pt] (0,0) -- (100,0) (0,52) -- (100,52);
   \draw[line width=\V pt] (0,0) -- (0,52) (100,0) -- (100,52);
   \foreach \x in {0,100} \foreach \y in {0,52}
      {\fill (\x,\y) circle (2.45pt);}
   \node at (50,63) {$\Top$};
   \node at (50,-11) {$\Bottom$};
   \node at (-14,26) {$\West$};
   \node at (117,26) {$\East$};
   \node at (50,26) {$\Sum$};
  \end{scope}
 }
\end{tikzpicture}
\caption{Maximizing the weights in \eqref{e:treesum} on a four-cycle. The
first matching determines $t$. The second estimates the sample
complexity.}\label{fig:matching}
\end{figure}

On the four-cycle in Figure~\ref{fig:matching}, the depths clockwise
from the top are $5,257,4,1$. The first weights $5,6,4,2$ give $U=10$
on the horizontal matching. At $p=2$ the common height
$t=2\log(20e)$ lies just below $\log_2 257$. Depth $257$ alone needs
a third step, so its weight becomes $3t$. With the new weights
$5,3t,4,1$ the vertical matching wins.

\FloatBarrier
\section{Open questions}\label{s:open}

The first unresolved case of the growth formula is $\delta(n)=1/n$.
By \eqref{e:critical} we have $\VP_{\cH}(1)\lesssim M_1(\cH)$.
Does the reverse bound hold for every class? Even for thresholds,
taking $j=u=1+\log^* N$ in Theorem~\ref{t:ordered} and using $M_1\le M_2$
leaves a gap of a logarithm,
\[
             u\lesssim M_1(\mathcal T_N)\lesssim u\log(eu).
\]
The dependence on $p_0>1$ in Theorem~\ref{t:rate} also leaves out
schedules such as $\delta(n)=1/(n\log(en))$, eventually between
$n^{-p}$ and $1/n$ for every fixed $p>1$. We do not know whether
$g(r)$ alone determines the cost there.

Theorem~\ref{t:main} and Proposition~\ref{p:agnostic} fix both the error
tolerance and the failure probability at $1/10$. As these parameters
vary, which conflict tolerances and radii govern the two costs? In
particular, how much does it cost to pass to agnostic excess error
at the same accuracy?

For finite classes, Section~\ref{s:rate} gives a finite search, but
even a single witness for $k$ has at least $k^{1+\lfloor k/64\rfloor}$
samples. Can one estimate $M_2$ within a constant factor in polynomial
time from a concept matrix?

A separate question concerns the size of the class itself. Nissim,
Stemmer and Tsfadia \cite[Open Question~2]{nst} ask for finite classes
$\cH_j$ with $|\cH_j|\to\infty$ for which $\log|\cH_j|$ grows faster
than every polynomial in $\vc(\cH_j)$ and private learning requires
$\Omega(\log|\cH_j|)$ samples. Stemmer and Tsfadia
\cite[Theorem~1.2]{st} obtain $\Omega(\log\log\log|\cH_j|)$ at VC
dimension at most two and slack $n^{-1.1}$. By Theorem~\ref{t:main}
this lower bound carries over to every fixed $1<p<\infty$. It falls
short of the requested logarithm. The planes of Section~\ref{s:lines}
cannot close the gap either, since their cost is $O_p(d\log(ed))$ at
VC dimension $2d$, however large the field.

\begingroup
\hyphenpenalty=10000\relax
\exhyphenpenalty=10000\relax
\paragraph{Formalization.}
The accompanying Lean~4 project \texttt{PrivatePAC} formalizes the
22 numbered theorems, lemmas, propositions and corollaries in
Sections~1--8. The file \texttt{RESULTS.tsv} lists the corresponding
declarations. Some proofs differ from those given here. For example,
the Lean proof of Lemma~\ref{l:cuts} uses a discrete grid for the trims.

\paragraph{AI usage.}
The authors chose the research problem and guided the development of
the proof strategies. They used OpenAI's GPT-6.3 Astra extensively to
explore mathematical arguments, search for counterexamples, and draft
most of the manuscript. The authors have checked and understood parts
of the mathematical arguments and take responsibility for the paper
as a whole.

\endgroup

\clearpage
\phantomsection

\end{document}